\documentclass[11pt]{article}
\usepackage[letterpaper,margin=1in]{geometry}

\usepackage{microtype}
\usepackage{graphicx}
\usepackage{subcaption}
\usepackage{booktabs} %

\usepackage{amsmath}
\usepackage{amssymb}
\usepackage{mathtools}
\usepackage{amsthm}

\usepackage{url}
\usepackage[utf8]{inputenc} %
\usepackage[T1]{fontenc}    %
\usepackage{url}            %
\usepackage{booktabs}       %
\usepackage{amsfonts}       %
\usepackage{nicefrac}       %
\usepackage{microtype}      %
\usepackage{xcolor}         %
\usepackage{caption}
\usepackage{multirow}
\usepackage{rotating}
\usepackage{tablefootnote}
\usepackage{graphicx}
\usepackage{natbib}
\usepackage{cases}
\usepackage{ulem}
\usepackage{xcolor}
\usepackage{enumitem}
\usepackage{tcolorbox}
\usepackage{adjustbox}
\usepackage{subcaption}
\usepackage{ragged2e}
\usepackage{pgfplots}
\pgfplotsset{compat=1.17}
\tcbuselibrary{breakable}
\usepackage{thmtools,thm-restate}
\usepackage{blindtext}

\usepackage{hyperref}
\usepackage[capitalize,noabbrev]{cleveref}
\usepackage{algorithm,algorithmic,xspace}
\theoremstyle{plain}
\newtheorem{theorem}{Theorem}[section]

\newtheorem{lemma}[theorem]{Lemma}

\theoremstyle{definition}
\newtheorem{definition}[theorem]{Definition}
\newtheorem{assumption}[theorem]{Assumption}
\theoremstyle{remark}

\definecolor{nmgray}{RGB}{229,229,229}

\renewcommand{\emph}[1]{{\textit{#1}}}

\usepackage{xcolor}
\definecolor{color1}{HTML}{105e8a}
\definecolor{color2}{HTML}{e99926}
\definecolor{color3}{HTML}{b82a0c}

\newcommand{\bress}{\texttt{BRESS}\xspace}

\newcommand{\Ext}{\texttt{EXT}}
\newcommand{\Exr}{\texttt{EXR}}

\newcommand{\boss}{\texttt{BOSS}\xspace}

\newcommand{\SeqRepL}{\texttt{SeqRepL}\xspace}

\DeclareMathOperator{\sign}{sign}

\usepackage{defs}

\title{Efficient Algorithms for Lifelong Representation Learning in Linear Bandits Beyond Task Diversity}
\author{%
  Thang Duong \\
  University of Arizona \\
  \texttt{thangduong@arizona.edu}
  \and
  Zhi Wang \\
  University of Wisconsin--Madison \\
  \texttt{zhiwang.cse@gmail.com}
  \and
  Chicheng Zhang \\
  University of Arizona \\
  \texttt{chichengz@cs.arizona.edu}
}
\date{}
\hypersetup{
  pdftitle={Efficient Algorithms for Lifelong Representation Learning in Linear Bandits Beyond Task Diversity},
  pdfauthor={Thang Duong, Zhi Wang, Chicheng Zhang}
}
\date{}

\begin{document}
\maketitle

\begin{abstract}

    We study lifelong learning in linear bandits, where a learner faces a sequence of tasks with a shared feature extractor. Many existing algorithms require diversity of tasks to establish meta-regret guarantees, while provable algorithms without requiring task diversity suffer from computational intractability. We establish a black-box reduction from the problem to \textit{online subspace selection}, also known as online principal component analysis: any online subspace selection algorithm with a low competitive ratio can be used as a subroutine of our proposed algorithm, \textit{BRESS}, to achieve low cumulative regret across tasks. As an example, we instantiate this reduction with the results from \cite{warmuth2008randomized} and show that \textit{BRESS} achieves a cumulative regret bound of $\tilde{O}\rbr{Nm \sqrt{\tau}+ N^{\frac{2}{3}} \tau^{\frac{2}{3}} d + Nd^2 +\tau m}$. 
    We demonstrate the computational efficiency empirically on a synthetic dataset. 

\end{abstract}

\section{Introduction}

Motivated by applications such as recommendation systems and personalized medicine, lifelong bandit learning has recently emerged as a practical paradigm.
In this problem, learning a common representation for a series of linear bandit tasks is of particular interest.
Specifically, a learning agent sequentially encounters $N$ linear bandit tasks \citep{yang2020impact,qin2022non} in a $d$-dimensional feature space, each lasting for $\tau$ time steps. 
A key characteristic of these tasks is that their reward parameter vectors reside within an $m$-dimensional linear subspace $B$ ($m \ll d$), which naturally captures settings where there is a common low-dimensional feature extractor that works for extracting the actions' feature for all tasks. Here, 
the learner's objective is to minimize its cumulative regret across all tasks (a.k.a. meta-regret) by effectively leveraging this shared subspace structure.

A naive baseline involves treating each task in isolation and applying a standard linear bandit algorithm, such as LinUCB~\citep{abbasi2011improved} or PEGE~\citep{rusmevichientong2010linearly}. This independent learning strategy, which we will subsequently refer to as the \emph{individual single-task baseline}, would result in a meta-regret upper bound of $\tilde{O}(Nd\sqrt{\tau})$\footnote{$\tilde{O}$ notation hides polylogarithmic factors in $\tau, N, d$}. On the other extreme, if the $m$-dimensional subspace common to all tasks were known a priori, the learner would only need to estimate the representation of each task's reward predictor in this subspace, resulting in a much better meta-regret of $\tilde{O}(Nm\sqrt{\tau})$. Of course, this subspace is not known ahead of time, so it may be reasonable to design strategies that try to learn it online and use the learned subspace to guide exploration in the tasks.

\begin{table}[tbp]
\centering
\setlength{\tabcolsep}{4pt}
\begin{adjustbox}{max width=\linewidth}
\begin{tabular}{|c|c|c|c|c|c|}
\hline
\multicolumn{1}{|c|}{Algorithm}                                        & \multicolumn{1}{c|}{\begin{tabular}[c]{@{}c@{}}Prior\\ info\end{tabular}} & \multicolumn{1}{c|}{\begin{tabular}[c]{@{}c@{}}Task Div. \\ assumption\end{tabular}} & \multicolumn{1}{c|}{\begin{tabular}[c]{@{}c@{}}Polynomial \\ time\end{tabular}} & \multicolumn{1}{c|}{\begin{tabular}[c]{@{}c@{}}Adv.\\ robustness\end{tabular}} & \multicolumn{1}{c|}{Regret guarantee(s)}                                                                                                                                                     \\ \hline
\begin{tabular}[c]{@{}l@{}}Indep. PEGE\\ for each task\end{tabular}    & \textbf{None}                                                             & \textbf{No}                                                                                    & \textbf{Yes}                   & N/A                                                                        & $\tilde{O}\rbr{Nd\sqrt{\tau} }$                                                                                                                                                              \\ \hline
\cite{qin2022non}                                                      & $m, \tau$                                                                 & Yes                                                                                   & \textbf{Yes}                   & Bad                                                                        & $\tilde{O}\rbr{Nm\sqrt{\tau} + dm \sqrt{\tau N} }$                                                                                                                                           \\ \hline
\cite{bilaj2024meta}                                                   & \textbf{None}                                                             & Yes                                                                                   & \textbf{Yes}                   & N/A                                                                        & \begin{tabular}[c]{@{}l@{}}at least\\ $O\rbr{N\sqrt{\tau} (d-m)\log \rbr{1 + \frac{m }{\lambda_{min}^{\Acal}(d-m)}}}$\end{tabular}                                                           \\ \hline
\begin{tabular}[c]{@{}l@{}}\cite{duong2024beyond} \end{tabular} & $N, m, \tau$                                                              & \textbf{No}                                                                           & No                             & \textbf{Good}                                                              & $\tilde{O}\Big(Nm \sqrt{\tau} + N^{\frac{2}{3}} \tau^{\frac{2}{3}} d m^{\frac13}+ Nd^2 + \tau m d\Big)$                                                                                      \\ \hline
\bress (ours)                                                          & $N, m, \tau$                                                              & \textbf{No}                                                                                   & \textbf{Yes}                   & \textbf{Good}                                                              & $\tilde{O}\rbr{Nm \sqrt{\tau}+ N^{\frac{2}{3}} \tau^{\frac{2}{3}} d + Nd^2 +\tau m }$                                                                                         \\ \hline
\end{tabular}
\end{adjustbox}
\caption{Comparisons of the settings, assumptions, and regret guarantees in this paper and previous works. 
The ``Adv robustness'' column indicates whether the algorithm is robust when the environment is designed adversarially. 
}
\label{tab:rel_works}
\end{table}

While significant progress has been made in the related parallel multi-task linear bandits problem~\citep[e.g.][]{yang2020impact,hu2021near,yang2022nearly, cella2023multi}, advancements in lifelong representation learning in linear bandits have been comparatively limited. 
Assuming that the action sets are well-conditioned ellipsoids and the task parameters are upper and lower bounded by some constants, \cite{qin2022non} proposed an efficient algorithm achieving a meta-regret of $\tilde{O}\rbr{Nm\sqrt{\tau} + dm \sqrt{\tau N} }$ with an additional task diversity assumption.
\cite{duong2024beyond} remove such a task diversity assumption by proposing an algorithm with a regret guarantee of $\tilde{O}\big (Nm \sqrt{\tau} + N^{\frac{2}{3}} \tau^{\frac{2}{3}} d m^{\frac13} \big)$; however, their algorithm has running time exponential in $d$ due to the need of enumerating over exponentially many candidate subspaces.
Thus, we ask the following question:

\begin{center}
\textit{Is it possible to design sequential multi-task linear bandit algorithms that achieve provably low meta-regret while being computationally efficient?}
\end{center}

In this paper, we provide an affirmative answer to this question. 
For ellipsoidal action sets and task parameters with bounded norms, we present  a computationally efficient algorithm that 
achieves a meta-regret of $\tilde{O}\rbr{Nm \sqrt{\tau}+ N^{\frac{2}{3}} \tau^{\frac{2}{3}} d + Nd^2 +\tau m }$, which significantly improves upon the individual single-task baseline $\tilde{O}(Nd\sqrt{\tau})$ when $N$ is large (so that the leading $N m \sqrt{\tau}$ term is dominant).

Our algorithm, Bandit REpresentation transfer by Subspace Selection (abbrev. \bress), reduces the sequential multi-task linear bandit problem to the online principal component analysis (PCA)
problem~\cite{warmuth2008randomized,nie2016online}.
We show that whenever we have an online Principal Component Analysis (PCA) algorithm with a low competitive ratio, \bress has a low meta-regret.
Specifically, for each new task $n$, if our algorithm chooses to meta-exploit a task, it selects a subspace $\hat{B}_n$ to approximate the true subspace $B$ and use it to guide the exploration process for task $n$ -- specifically, it focuses on exploring actions in the $m$-dimensional subspace spanned by $\hat{B}_n$. When it chooses to meta-explore a task, it uses exploration to obtain a noisy estimate of task parameter $\hat{\theta}_n$ as feedback and uses it to update $\hat{B}_n$. When plugging into specific online PCA algorithms such as~\citet[][Alg. 5]{warmuth2008randomized}, our algorithm achieves the claimed regret bound.
For comparison, we present our results and the theoretical results most closely related to our work in Table~\ref{tab:rel_works}.

We empirically demonstrate the effectiveness of our algorithm in both adversarial and task-diversified simulated environments and demonstrate the efficiency of our algorithm compared to the baselines of \cite{qin2022non} and \cite{duong2024beyond}.

\section{Related work}
\label{sec:relwork}

\subsection{Lifelong learning for linear bandit}

In the lifelong representation learning for linear bandit setting, \cite{qin2022non} introduces a task diversity assumption, which posits that any sufficiently large subset of tasks adequately spans the $m$-dimensional subspace in a well-conditioned manner. This assumption is often hard to verify or may not hold in practice. Based on this assumption, and that the action space is an ellipsoid, and the task parameters are upper and lower bounded by some constants, they design an algorithm with a meta-regret bound of $\tilde{O}\rbr{Nm\sqrt{\tau} + dm \sqrt{\tau N} }$.  \cite{qin2022non} uses singular value decomposition (SVD) to estimate the global feature extractor $B$ through the feedback received from a deterministic exploration schedule, which is susceptible to adversarial choices of task sequences, as we demonstrated in Section~\ref{sec:experiment}.
In the same setting but with the task parameters  unrestricted, one has a lower bound of  $\Omega\rbr{Nm\sqrt{\tau} + d \sqrt{m\tau N} }$ \footnote{\label{note1}\cite{qin2022non} provides this lower bound without a proof. We provide the proof in Theorem \ref{thm:lower_bound}.}

Aiming to remove the task diversity assumption, \cite{duong2024beyond}'s algorithm achieves a meta-regret upper bound of $\tilde{O}\big (Nm \sqrt{\tau} + N^{\frac{2}{3}} \tau^{\frac{2}{3}} d m^{\frac13} + Nd^2 + \tau m d \big)$ by maintaining a distribution over an $\varepsilon$-net of potential $m$-dimensional subspaces $B$  that has size exponential in $d$. They also don't use a fixed exploration schedule but explore each task with probability $p$. Besides generalizing \cite{duong2024beyond}, by using \cite{warmuth2008randomized}, our algorithm \bress achieves both a better regret guarantee and is more computationally efficient than \cite{duong2024beyond}.

In a related study, \cite{bilaj2024meta} considers a setting where task parameters are independently and identically distributed, exhibiting high variance within an $m$-dimensional subspace and low variance in the orthogonal directions. From \cite{duong2024beyond}'s analysis, \cite{bilaj2024meta}'s regret guarantee
can be as large as $\tilde{O}( N d \sqrt{\tau} )$. We refer the readers to Table~\ref{tab:rel_works} for a concise comparison between our work and other relevant studies.

Other than the lifelong representation learning, \cite{soare2014multi, do2023multi} analyzes the multi-task setting where the tasks are $\varepsilon$-similar to each other (i.e., $\|\theta - \theta'\|\leq \varepsilon$). The authors use the $\varepsilon$-similar properties across tasks to develop an algorithm that builds a confidence bound around a center, which is the multi-task regularized least-squares estimation based on all the observations of previous tasks.

\subsection{Competitive Ratio and Online-PCA}

Although there are many works studying the regret analysis of online algorithms, \citep{sleator1985amortized} was the first to suggest comparing an online algorithm to an optimal offline algorithm, which \cite{karlin1988competitive} later coined as \textit{competitive analysis}. \citep{buchbinder2012unified,borodin2005online,albers2003online} comprehensively study the competitive analysis framework of online algorithms, where the goodness of an algorithm is evaluated relative to a baseline with the performance of the best offline algorithm that has complete knowledge of the future. After much work on the analysis of different settings, \citep{kakade2007playing} studies the competitive ratio for linear optimization problems, both in the full-information setting and the bandit setting. 
In our paper, we use the competitive ratio guarantee of a subspace selection algorithm to develop the regret analysis for the sequential multi-task linear bandit problem in Theorem \ref{thm:upper_bound}.

The online subspace selection problem, also known as the online PCA problem, has been studied extensively.  
\citep{nie2016online,warmuth2008randomized,garber2015online}
study online PCA with the objective of minimizing the cumulative loss. Here, for a (possibly adversarial) stream of $N$ data points, the data point $x_n \in \RR^d$ is projected (compressed) to an $m$-dimensional subspace, represented by the projection matrix $P_n$.
The goal of \textit{uncentered Online-PCA} is to minimize the cumulative compression loss $\sum_{n=1}^N \|x_n - P_nx_n\|^2$. 

Many works focus on the setting where the data points $x_n$'s are stochastic and aim to output a final subspace that approximates the top principal components of the population~\citep{mitliagkas2013memory,balsubramani2013fast,jain2016streaming,arora2013stochastic}. 
Variants of the online subspace selection problem have also been studied,  including dynamic regret~\cite{yuan2019online} and bandit feedback in~\cite{kotlowski2019bandit,lattimore2021bandit}.

\section{Preliminaries}

\subsection{Lifelong learning for linear bandit}

\label{sec:seq_bandit_prob}

Consider a sequential learning problem involving $N$\footnote{We abuse the notation $N$ to mean the number of rounds in the Online subspace selection problem and the number of tasks in the sequential multi-task linear bandit problem. This was done to ensure consistency and make it easy to follow when applying the competitive ratio result in the sequential multi-task linear bandit's analysis.} distinct $d$-dimensional linear bandit tasks, denoted by $\theta_1, \cdots, \theta_N \in \RR^d$, each interacted with a horizon of $\tau$ steps. A key characteristic of these tasks is that they reside within an $m$-dimensional linear subspace of $\RR^d$ (as detailed in Assumption \ref{assum:rep}). Specifically, for each task $n$ and at each time $t$, the algorithm selects an action $a_t^n$ from a predefined action set $\Acal$ (which adheres to Assumption \ref{assum:linear_bandit}) and observes a reward $r_{t}^n = \inner{a_t^{n}}{\theta_n} + \eta_{t}^n$, where $\eta_{t}^n$ represents independent, zero-mean noise that is $1$-sub-Gaussian. Upon completion of task $n$, the process is repeated for the subsequent task.

The learning agent's objective is to minimize the total (pseudo) regret accumulated across all tasks. 
The expected pseudo-regret for a single task $n$ over its horizon is defined as $R^n_{\tau} := \tau \cdot \max_{a \in \Acal} \inner{a}{\theta_n} - \EE \sbr{ \sum_{t=1}^{\tau} \inner{a_t^{n}}{\theta_n}}$. Consequently, the cumulative meta-regret across all $N$ tasks is given by:
\begin{equation}
\begin{split}
R_{\tau} &:= \sum_{n=1}^N R^n_{\tau}\\
&=
\sum_{n=1}^N \rbr{\tau \cdot \max_{a \in \Acal} \inner{a}{\theta_n} - \EE \sbr{\sum_{t=1}^{\tau} \inner{a_t^{n}}{\theta_n}}}.
\end{split}
\label{eq:regret}
\end{equation}

\begin{assumption}[Low-Dimensional Structure of Task Parameters]
Suppose $m < d$. For the set of task parameters $\theta_1, \cdots, \theta_N$, there exists: (i) a global feature extractor $B \in \RR^{d \times m}$ with orthonormal columns, and (ii) a corresponding set of task vectors $w_1, \ldots, w_N \in \RR^m$, such that for every task $i \in [N]$, the parameter $\theta_i$ can be expressed as $\theta_i = B w_i$. 
\label{assum:rep}
\end{assumption}
In line with prior work \citep{rusmevichientong2010linearly,duong2024beyond}, we also impose structure on the action space $\Acal$, specifically assuming it to be an ellipsoid, and a bound on the $\ell_2$ norms of the task parameters.

\begin{assumption}[Linear Bandits with Ellipsoid Action Set]
\label{assum:linear_bandit}
The feasible action set is given by the ellipsoid $\Acal := \{x \in \RR^d: \; x^{\top}M^{-1}x \leq 1\}$, where $M$ is a symmetric and positive definite matrix.
Additionally, we assume the existence of constants $\theta_{\min}$ and $\theta_{\max} \leq 1$ such that for all tasks $n \in [N]$, the $\ell_2$ norm of the task parameter is bounded as $\theta_{\min} \leq \|\theta_n\|_2 \leq \theta_{\max}$. 
\end{assumption}

\subsection{Online PCA}
\label{sec:prob_comp_ratio}

The online PCA problem, first studied in~\citep{warmuth2008randomized}, is an online decision-making problem with adversarial sequences. In each round, the learner chooses a semi-orthogonal matrix $B_n \in \RR^{d \times k}$ (i.e., $B_n^\top B_n = I_k$) representing a $k$-dimensional subspace, and observes a vector $x_n \in \RR^{d}$; its loss at round $n$ is measured by the projection error of $x_n$ on $B_n$, formally, $\| B_{n,\perp}^\top x_n\|^2 = \inner{ I - B_n B_n^\top}{x_n x_n^\top}$.
The goal of the learner is to minimize its total reconstruction error. We define competitive ratio guarantees of an online PCA learner in the following:

\begin{definition}[Competitive Ratio]
    An algorithm $\Gcal$, which takes a fixed input sequence $x_1,  \cdots, x_N$ such that $\|x_n\|_2\leq1$ for all $n \in [N]$, has a competitive ratio $(b,c)$ if
    its cumulative loss compared to the best fixed action in hindsight is: 
    \[
    \EE_{\Gcal} \sbr{\sum_{n=1}^N \| B_{n,\perp}^\top x_n\|^2}
    \leq 
    b  \min_{B \in \RR^{d \times k}, B^\top B = I_k} \sum_{n=1}^N \| B_\perp^\top x_n \|^2
    + c,
    \]
    for some $b \geq 1, c > 0$.
    \label{def:comp_ratio}

\end{definition}

Various algorithms have established such competitive ratio guarantees, e.g.~\cite{warmuth2008randomized,nie2016online}.

\section{Sequential Representation Learning for Multi-task Linear Bandit}
\label{sec:multitask-bandits}
\subsection{Algorithm}

As stated in \cite{duong2024beyond},  
without \cite{qin2022non}'s Task Diversity assumption, it's non-trivial for the learner to efficiently estimate the global feature extractor $B$. Instead, the learner must infer $B$ based on the knowledge acquired from previously encountered situations while dealing with uncertainty for future tasks.

\paragraph{High-level Overview:} Our approach tackles the sequential multi-task bandit problem by employing a bi-level strategy for simultaneously learning and leveraging an online estimator of the ground truth subspace $B$.

\begin{itemize}[leftmargin=*,itemsep=0pt]

    \item At the upper level, for each task $n$, the learner faces two key decisions: (1) whether to engage in meta-exploration or meta-exploitation, and (2) if choosing meta-exploitation, which subspace $\hat{B}_n$ to employ to estimate $\theta_n^*$ sample-efficiently. To address these decisions, we introduce Algorithm~\ref{alg:baron}, designed to make these choices in a feedback-driven manner to ensure minimal meta-regret.
 
    \item At the lower level, for each task $n$, the learner executes meta-exploration and meta-exploitation
    depending on the decision made at the upper level. The first option, meta-exploration, performs exploration without relying on prior knowledge of $B$, using a variant of a full-dimensional linear bandit algorithm (specifically, PEGE ~\cite{rusmevichientong2010linearly}, detailed in Algorithm~\ref{alg:exr_procedure}). The second option, meta-exploitation, involves incorporating a learned subspace $\hat{B}$ as prior information, aiming for 
    a more sample-efficient estimation of $\theta_n^*$ that results in 
    reduced regret (Algorithm~\ref{alg:ext_procedure}). Since Algorithm~\ref{alg:exr_procedure} and \ref{alg:ext_procedure} have been proposed in previous work~\cite{duong2024beyond}, we only give a brief recap of them in Appendix \ref{appendix:alg_details} for completeness.

\end{itemize}

\begin{algorithm}[tb]
    \caption{BRESS: Bandit REpresentation transfer by Subspace Selection}
    \label{alg:baron}
    
    \begin{algorithmic}[1]
    \STATE {\bfseries Input:} Task length $\tau$, number of tasks $N$, task dimension $d$, subspace dimension $m$, exploration rate $p$, and a subspace selection algorithm $\Gcal$.
    \STATE {\bfseries Initialize:} A  dataset $D_1 = \cbr{\emptyset}$ for $\Gcal$ to estimate the subspace
    
    \FOR{$n \in [N]$:}
    \STATE Select $\hat{B}_n \leftarrow \Gcal(D_n)$ \label{alg:boss-line-svd}
    \STATE With probability $p$: $Z_n =1$, otherwise $Z_n =0$
    
    \IF{$Z_n=1$
    }\label{alg:boss-line-exr}
    \STATE Perform meta-exploration using Algorithm \ref{alg:exr_procedure} and receive $\hat{\theta}_n$
    \STATE Set
$x_n=\hat\theta_n/\max\{1,\|\hat\theta_n\|_2\}$
\STATE Update
$D_{n+1}=\operatorname{append}(D_n,x_n)$

    \ELSE \label{alg:boss-line-ext}
    \STATE Perform meta-exploitation using Algorithm \ref{alg:ext_procedure} with $\hat{B}_n$
    \STATE Set $x_n=0$ and update
$D_{n+1}=\operatorname{append}(D_n,x_n)$
    \ENDIF
    \ENDFOR
    \end{algorithmic}
\end{algorithm}

A more detailed description of the full algorithm is in Appendix \ref{appendix:alg_details}. Below, we show the regret guarantee of Algorithm \ref{alg:baron}, using a subspace selection algorithm $\Gcal$ with competitive ratio guarantees, in Theorem \ref{thm:upper_bound}.

\begin{restatable}{theorem}{upperBoundThm}
    \label{thm:upper_bound}
    Suppose $\Gcal$ has competitive ratio $(b,c)$. 
    Assuming that the task parameter sequence
is fixed in advance and
$\tau\geq\max\{d,m^2\}$, let the meta-exploration rate $p=\min \sbr{\rbr{\frac{\tau c^2}{bN^2 d^2}}^{\frac{1}{3}}, 1}$, the meta-exploration's exploration duration $\tau_1 =  \lceil \min \rbr{d \sqrt{\frac{b\tau}{p}}, \tau} \rceil$, and the meta-exploitation's exploration duration $\tau_2=\lceil m\sqrt{\tau}\rceil$. Under Assumption \ref{assum:rep} and \ref{assum:linear_bandit}, the meta-regret\footnote{We omitted the bound's dependency on $\theta_{\min}$ and $\theta_{\max}$.} of Algorithm \ref{alg:baron} satisfies:
    \begin{align}
        \begin{split}
             R_\tau \leq \tilde{O}\rbr{Nm \sqrt{\tau}+ b^{\frac13}c^{\frac13} N^{\frac{2}{3}} \tau^{\frac{2}{3}} d^{\frac{2}{3}} + bNd^2 +\tau c }.
         \end{split}
        \label{eqn:meta-regret-bound}
    \end{align} 

\end{restatable}

The proof of Theorem \ref{thm:upper_bound} is in Appendix 
\ref{appendix:seq_rep_upper}. Specifically, in the proof of Lemma \ref{lem:cum_cost}, the competitive ratio guarantee of $\Gcal$ implies that
\begin{equation}
\EE\!\left[
\sum_{n=1}^N
\|\hat B_{n,\perp}^\top x_n\|_2^2
\right]
\leq
b\,\EE\!\left[
\min_{\bar B^\top\bar B=I_m}
\sum_{n=1}^N
\|\bar B_\perp^\top x_n\|_2^2
\right]+c.
\label{eq:apply_comp_ratio}
\end{equation}

Using \eqref{eq:apply_comp_ratio}, we have an upper bound on the subspace estimation error, which can be used to bound the regret of all meta-exploitation tasks, leading to the meta regret upper bound in ~\eqref{eqn:meta-regret-bound}. Using \cite{warmuth2008randomized}'s Uncentered Online PCA as the subspace selection algorithm $\Gcal$ in Algorithm \ref{alg:baron}, we show $\Gcal$'s competitive ratio, $\rbr{1.5, 2m \log \frac{d}{m}}$, and the regret guarantee in Corollary \ref{cor:upper_bound_wk}, for which the proof can be found in Section \ref{appendix:corollary} of the Appendix.

\begin{restatable}{corollary}{upperBoundCor}
Assuming that $m \leq \frac{d}{2}$, using the Uncentered Online PCA algorithm in \cite{warmuth2008randomized} with uniform initialization and learning rate $\eta=\log 2$, the meta-regret of Algorithm \ref{alg:baron}, with $p=\min \sbr{\rbr{\frac{2.67\tau m^2 \log^2\frac{d}{m}}{N^2 d^2}}^{\frac{1}{3}}, 1}$ and $\tau_1 =  \min \rbr{d \sqrt{\frac{1.5\tau}{p}}, \tau} $, is:
\begin{align}
     R_\tau \leq\tilde{O}\rbr{Nm \sqrt{\tau}+ N^{\frac{2}{3}} \tau^{\frac{2}{3}} d + Nd^2 +\tau m }.
\end{align}
\label{cor:upper_bound_wk}

\end{restatable}

\paragraph{Comparison against prior results.} Compared with \cite{duong2024beyond}, our regret bound is better both in terms of the first two dominant terms and the ``burn-in'' initial learning costs (in addition to being more computationally efficient). Compared with \cite{qin2022non}, we remove the Task Diversity requirement in exchange for a slightly worse regret bound. Removing the Task Diversity assumption with \bress can be useful because this assumption is often hard to verify or may not hold in practice.

\paragraph{Comparison against Individual Single-Task baseline.} The meta-regret of learning each task independently is $O(N d \sqrt{\tau})$. Our derived meta-regret guarantee offers an improvement over this baseline under the conditions that $\tau \gg d^2$ and $N \gg  \sqrt{\tau}$. Expanding the parameter ranges where our guarantee outperforms the individual single-task baseline remains an important question for future research.

\section{Experiments}
\label{sec:experiment}

In this section\footnote{The codebase associated with this work is available at \url{https://github.com/duongnhatthang/BOSS}. We build our code on top of \cite{duong2024beyond}.
}, we detail a comparative analysis of our \bress algorithm's performance against the baselines within simulated environments. The algorithms under evaluation are:
\begin{itemize}[leftmargin=*, itemsep=0pt]
    \item \SeqRepL: our implementation of the method presented in \citep{qin2022non}, where the estimate $\hat{B}_n$ is derived via SVD. 
    Tasks for meta-exploration follow the deterministic sequence $n=1+i^2$ for $i=0,1,2,\ldots$, with tasks numbered from one.
    \item \boss: A computationally efficient approximation of \cite{duong2024beyond}'s algorithm, utilizing a set of 100,000 experts sampled uniformly at random.
    \item PEGE and PEGE-oracle: independent per-task PEGE learners in the ambient space and the true subspace, respectively.
\end{itemize}

The experimental setup involves parameters $(N, \tau, d, m) = (6000, 2000, 10, 3)$. The action space $\mathcal{A}$ is the unit ball, i.e., $M = I_d$, and the reward noise is independent standard Gaussian. For each trial (i.e. random seed), we draw an orthonormal basis $B$ uniformly at random. For each task $n$, we draw independent uniform coefficients on $[-1,1]$ for the eligible columns of $B$ and rescale their linear combination to a norm $\lambda_n$ drawn independently and uniformly from $[0.8,1]$. In the delayed-reveal setting, let $B_n \in \mathbb{R}^{d \times m_n}$ represent the basis of the revealed subspace, with $m_n$ increasing to $1, 2, 3$ at $n = 1, 501, 1001$, respectively. The adversary hides all new subspace directions on SeqRepL's scheduled exploration tasks, where only the first direction is eligible. On other tasks the eligible directions are all revealed directions except the first, once a second direction has been revealed. Before then, only the first direction is eligible.

We use the standard PEGE subroutines and PCA learning-rate heuristic, defined in the notebook from our code, with unit-ball clipping for the PCA update. 
BRESS uses full-horizon meta-exploration on the first task. For subsequent tasks, $(\tau_1,\tau_2)=(1000,300)$, with $p=0.065$ in the delayed-reveal setting and $p=0.15$ in the early-reveal setting. The BRESS curves summarize five independent trials. The shaded regions show the mean plus or minus one pointwise standard deviation. For display, the error curves and their band boundaries use a centered 101-task moving average, truncated at reveal boundaries and at the ends of the sequence.

\begin{figure*}[!ht]
\begin{subfigure}{.33\textwidth}
  \centering
  \includegraphics[width=\linewidth]{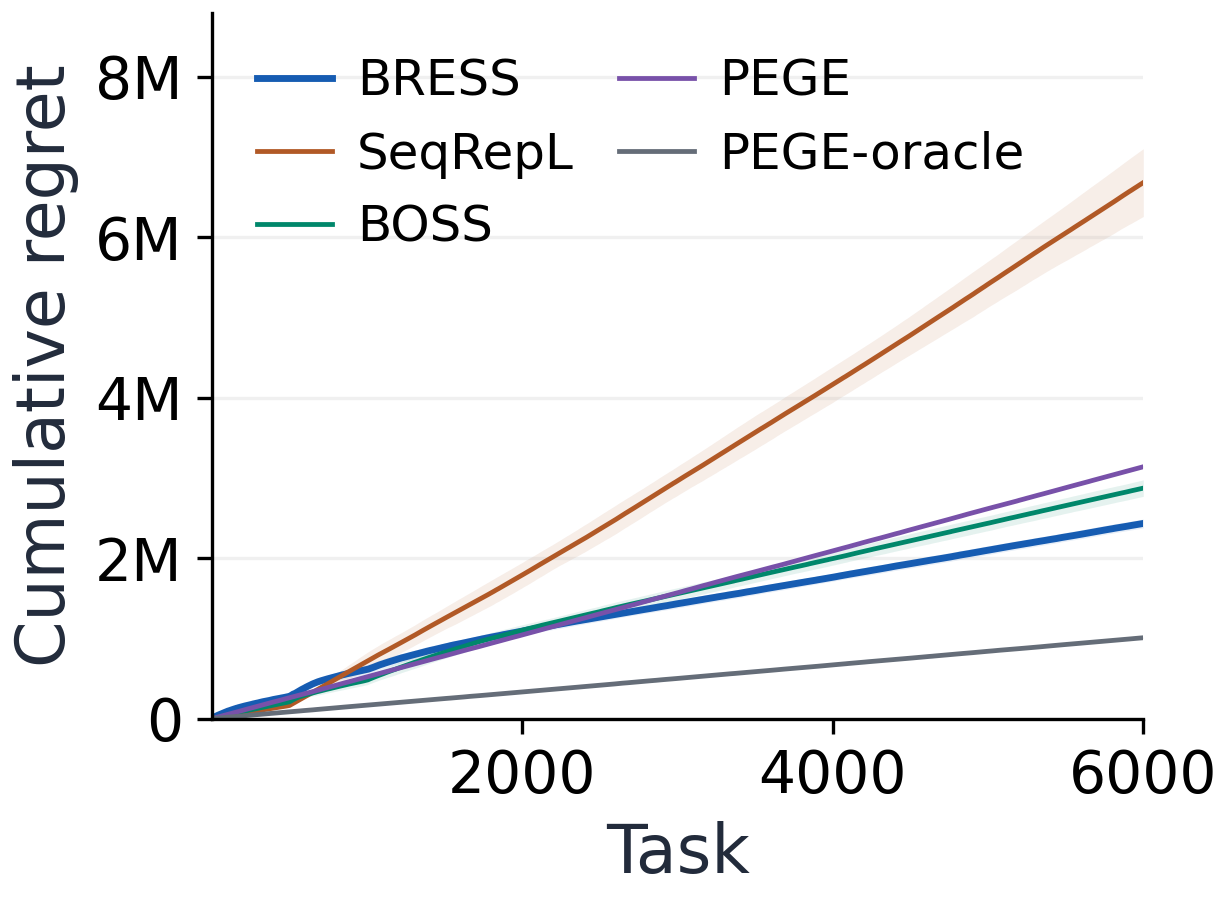}
  \caption{\label{fig:sfig1}}
\end{subfigure}%
\begin{subfigure}{.33\textwidth}
  \centering
  \includegraphics[width=\linewidth]{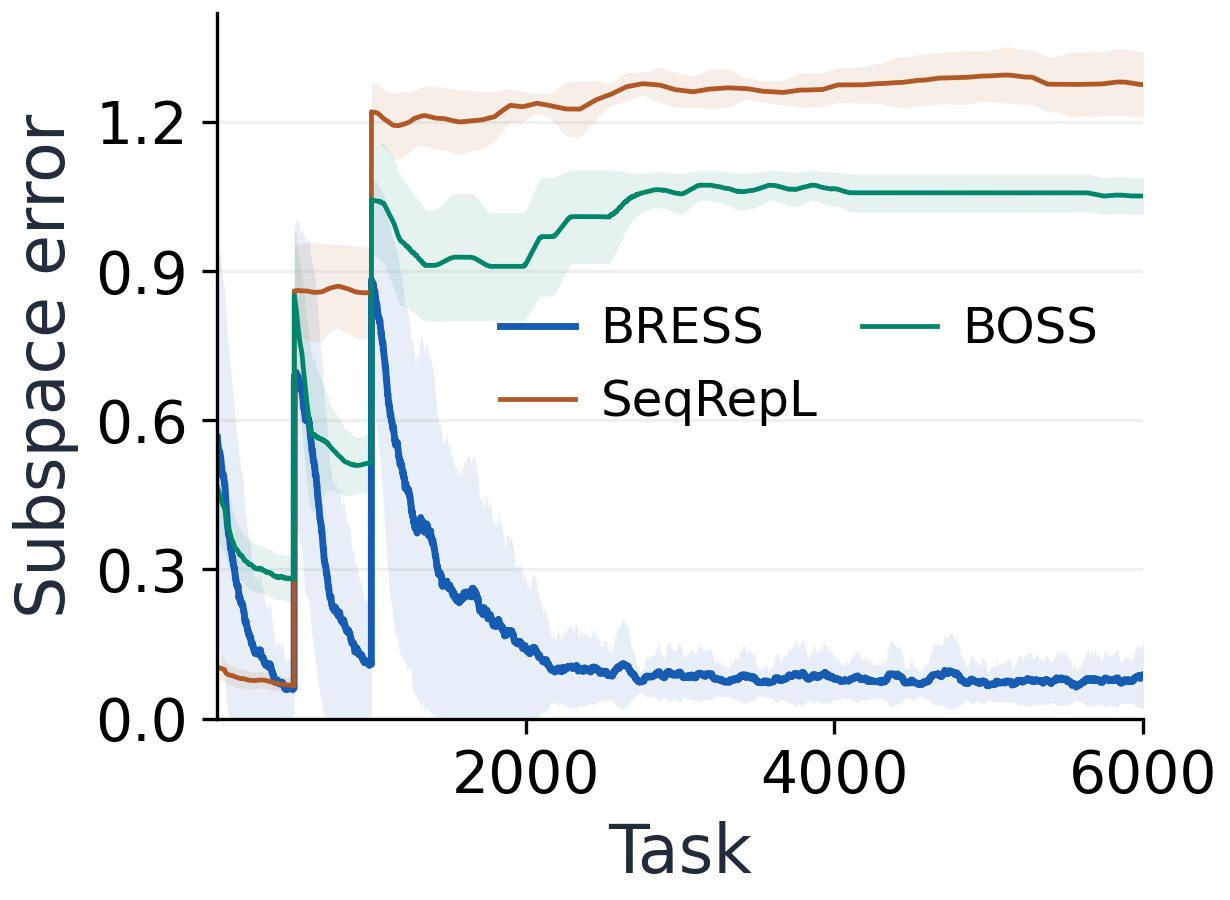}
  \caption{\label{fig:sfig2}}
\end{subfigure}%
\begin{subfigure}{.33\textwidth}
  \centering
  \includegraphics[width=\linewidth]{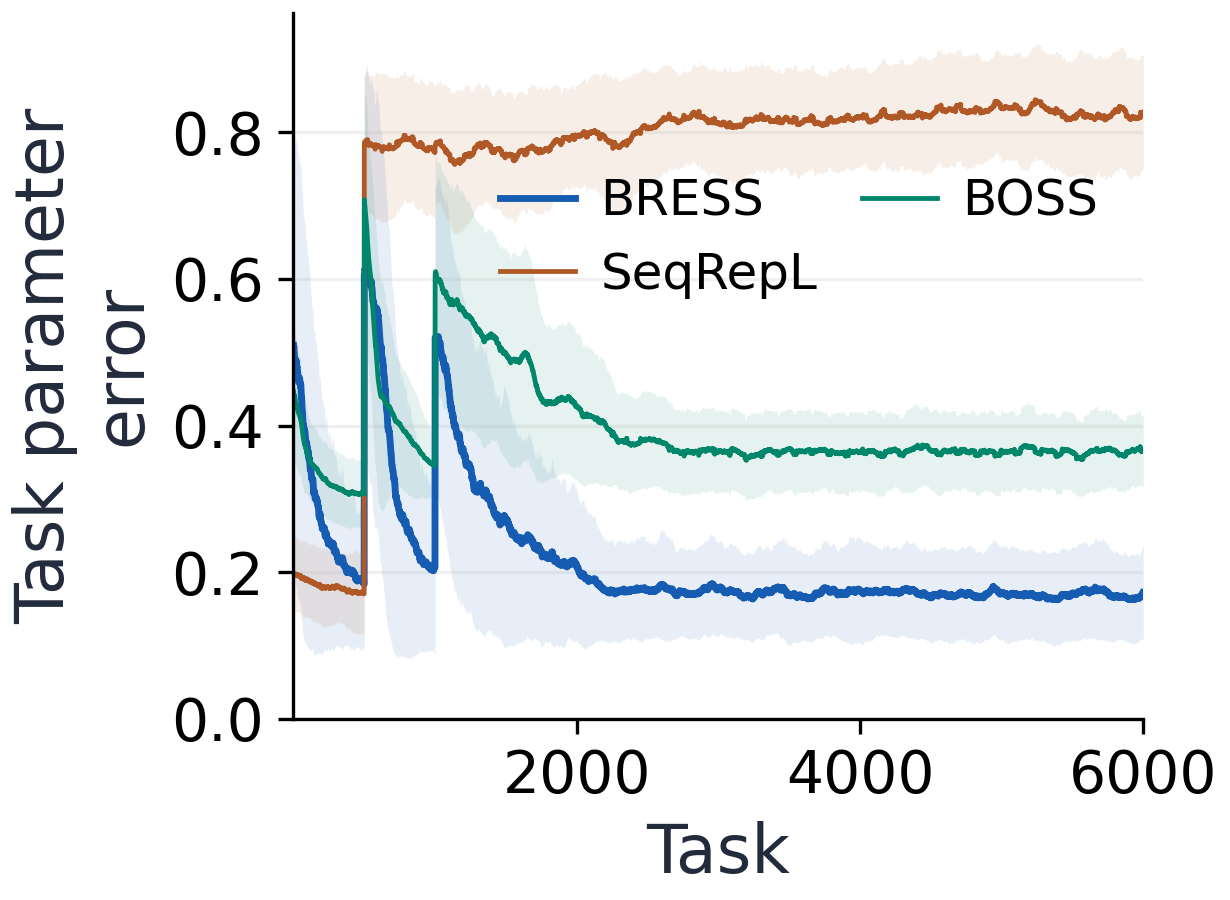}
  \caption{\label{fig:sfig3}}
\end{subfigure}
\caption{Cumulative regret, subspace error, and task-parameter error for \bress and the baselines in the delayed-reveal setting.}
\label{fig:exp_results}
\end{figure*}

Figure~\ref{fig:sfig1} illustrates the evolution of cumulative regret with the number of tasks. At the end of the run, \bress has lower cumulative regret than both the \boss and \SeqRepL baselines.

Figure~\ref{fig:sfig2} displays $\|\hat{B}_{n,\perp}^{\top} B_n\|_{\mathrm{F}}$, a metric quantifying how much of the revealed subspace $B_n$ lies outside the estimated subspace after processing task $n$. The changes in subspace error around tasks 501 and 1001 coincide with the introduction of new directions. Figure~\ref{fig:sfig3} shows the task-parameter error $\|\hat{\theta}_n-\theta_n\|_2$ after task $n$.

\begin{figure*}[!ht]
\begin{subfigure}{.33\textwidth}
  \centering
  \includegraphics[width=\linewidth]{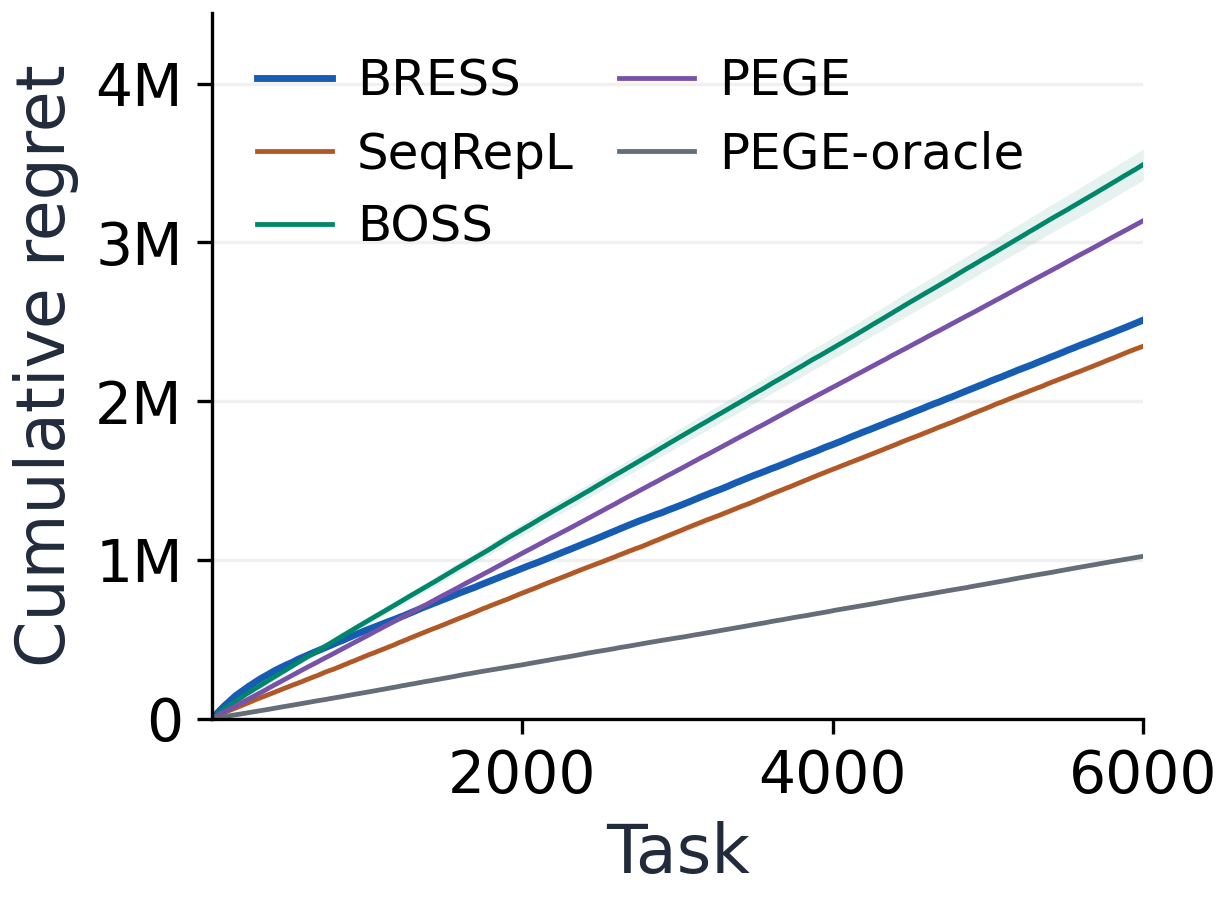}
\end{subfigure}%
\begin{subfigure}{.33\textwidth}
  \centering
  \includegraphics[width=\linewidth]{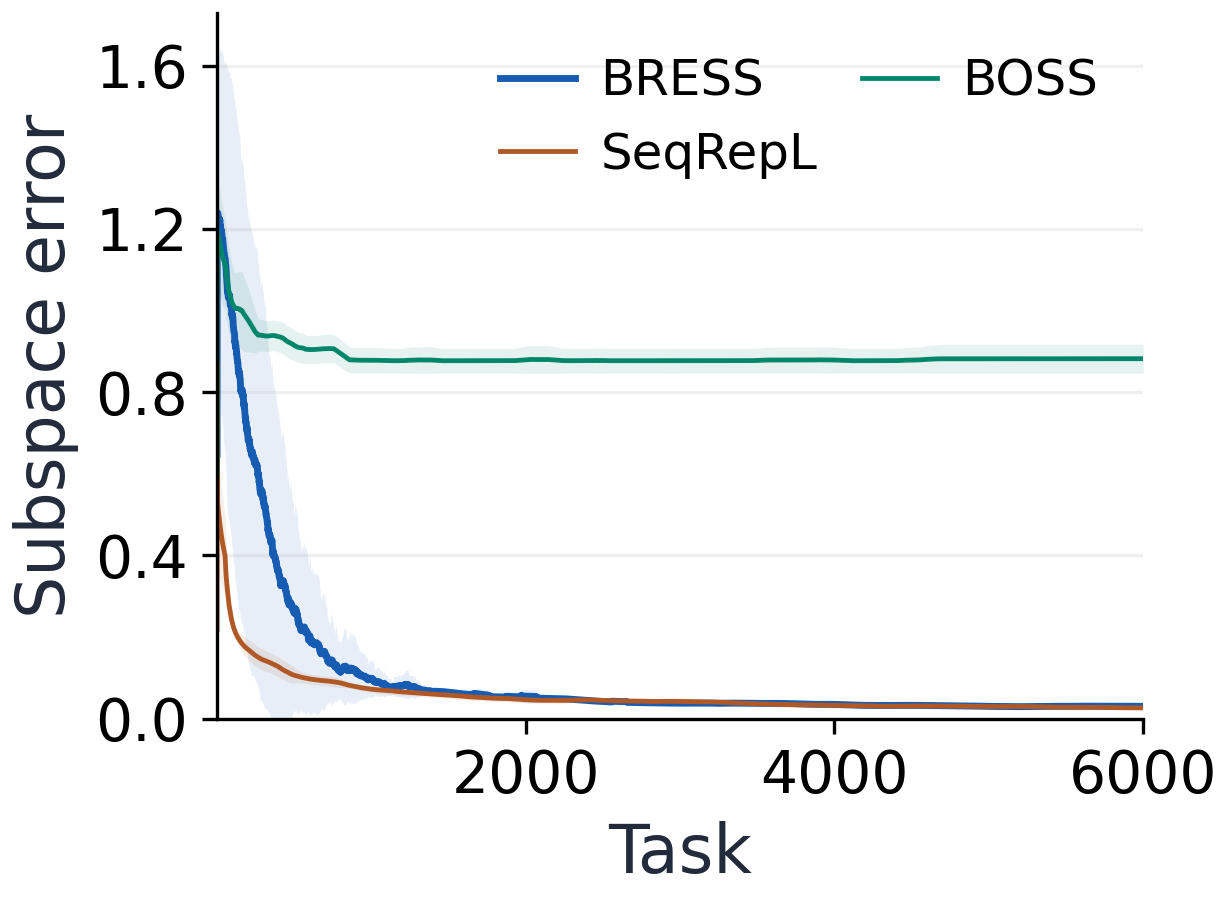}
\end{subfigure}%
\begin{subfigure}{.33\textwidth}
  \centering
  \includegraphics[width=\linewidth]{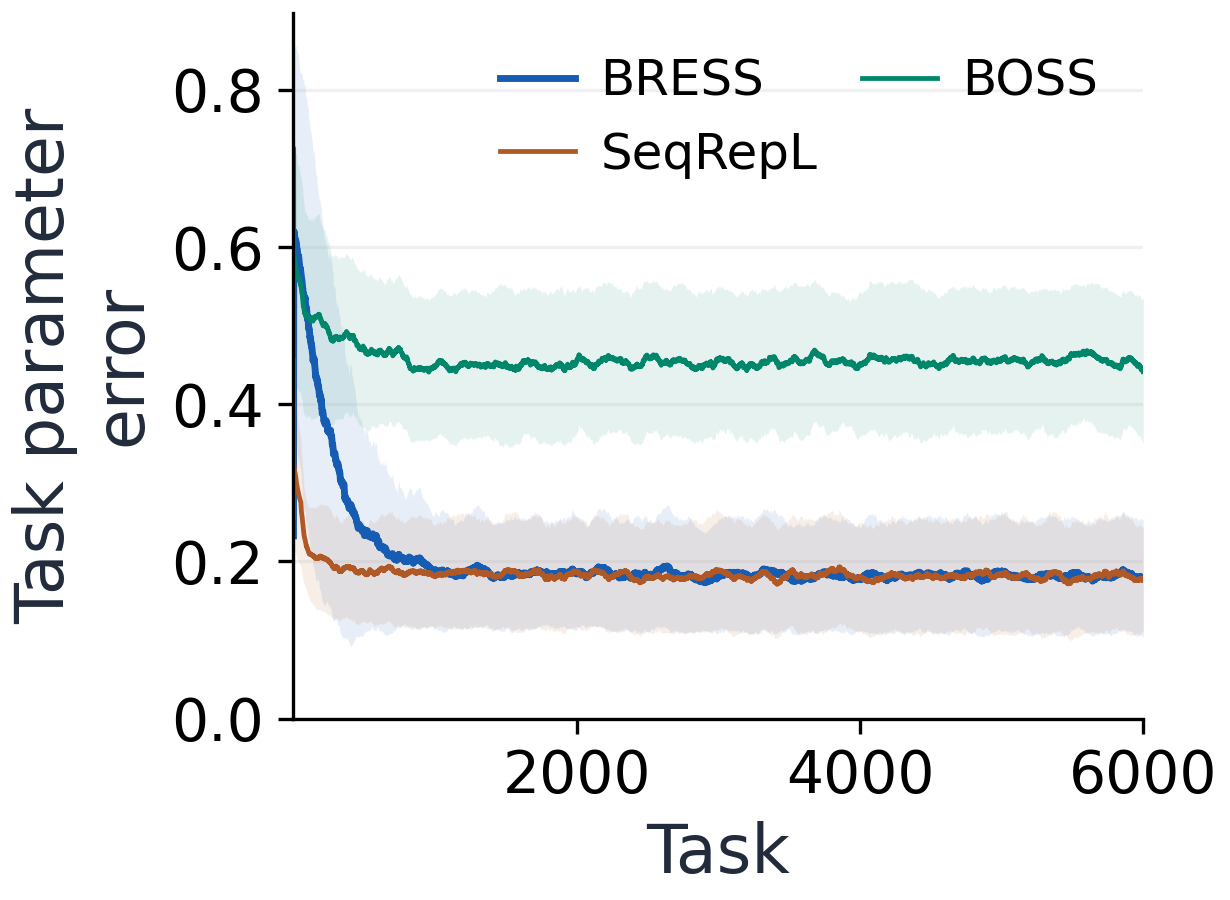}
\end{subfigure}
\caption{Cumulative regret, subspace error, and task-parameter error for \bress and the baselines in the early-reveal setting.}
\label{fig:div_exp_results}
\end{figure*}

In Figure~\ref{fig:div_exp_results}, we compare our performance with the baseline algorithms in a setting where the three directions are revealed on tasks 1, 2, and 3. Every task uses all directions revealed so far, with the same coefficient sampling and rescaling procedure.

In this setting, the subspace error of \bress and \SeqRepL decreases as more tasks are seen. \bress finishes with lower cumulative regret than \boss and higher cumulative regret than \SeqRepL.

\section{Discussion and Future Work}

In this paper, we give a reduction of the Sequential Representation Transfer in Multi-task Linear Bandit problem to the Subspace selection (Online PCA) problem. Our \bress algorithm achieves the regret guarantee of $\tilde{O}\rbr{Nm \sqrt{\tau}+ N^{\frac{2}{3}} \tau^{\frac{2}{3}} d + Nd^2 +\tau m }$ without requiring the Task Diversity assumption as previous methods. 
We also show that the lower bound of this problem is $\Omega \left ( Nm \sqrt{\tau}+d \sqrt{m \tau N}\right )$.

In the future, we 
want to close the gap with the lower bound and remove the ellipsoid action set Assumption \ref{assum:linear_bandit} in the Sequential Representation Transfer in Multi-task Linear Bandit problem. 

\section*{Impact Statement}

This paper presents work whose goal is to advance the field of Machine
Learning. There are many potential societal consequences of our work, none of
which we feel must be specifically highlighted here.

\bibliography{references}
\bibliographystyle{plainnat}

\newpage
\appendix

\section{Algorithm details}
\label{appendix:alg_details}
As described in the paper, Algorithm \ref{alg:baron} deploys a bi-level strategy for simultaneously learning and leveraging the estimated $B$. We now provide a more detailed explanation of each level.

\paragraph{Lower-Level Algorithms.} As previously mentioned, Algorithm~\ref{alg:exr_procedure} serves the purpose of meta-exploration. When applied to task $n$, it simultaneously achieves two objectives: obtaining an unbiased estimate of $\theta_n$ and maintaining a reasonable regret bound for the current task. During the initial $\tau_1$ steps (lines \ref{alg:meta-exr-0} to \ref{alg:meta-exr-1}), the learner selects actions from the set $\{\lambda_0 e_i\}_{i=1}^d$, which span the action space $\mathcal{A}$. Here, $e_i$ represents the $i$-th standard basis vector in $\mathbb{R}^d$, and $\lambda_0 = \sqrt{\lambda_{\min}(M)}$ is a constant factor ensuring that $\lambda_0 e_i \in \mathcal{A}$ (as per Assumption~\ref{assum:linear_bandit}). Subsequently, the task parameter $\hat{\theta}_n$ is estimated (line \ref{alg:meta-exr-2}), and the learner acts greedily for the remainder of the task (line \ref{alg:meta-exr-3}). The performance guarantee of this algorithm, originally established by~\cite{rusmevichientong2010linearly}, is summarized in Lemma~\ref{lem:exr_procedure}.

On the other hand, Algorithm~\ref{alg:ext_procedure} is designed for meta-exploitation. It takes a subspace, represented by its orthonormal basis $\hat{B}_n$, as input. When applied to task $n$, it can yield a lower regret compared to Algorithm~\ref{alg:exr_procedure} if the provided subspace effectively captures $\theta_n$. Instead of exploring the entire $d$-dimensional action space, the learner restricts its exploration to the subspace induced by $\hat{B}_n$ (lines \ref{alg:meta-ext-0} and \ref{alg:meta-ext-1}). Following this, the low-dimensional task parameter $\hat{w}_n$ is estimated (line \ref{alg:meta-ext-2}), and the learner adopts a greedy strategy for the rest of the task (line \ref{alg:meta-ext-3}). The performance guarantee for this algorithm, originally presented by~\cite{yang2020impact}, is detailed in Lemma~\ref{lem:ext_procedure}.

Lemma~\ref{lem:ext_procedure} highlights the opportunistic nature of Algorithm~\ref{alg:ext_procedure}. If $\theta_n$ lies entirely within the subspace spanned by $\hat{B}_n$ (i.e., $\| \hat{B}_{n,\perp}^\top \theta_n \| = 0$), the regret bound becomes $R_\tau^n \leq O\rbr{ \tau_2 + \tau \cdot \frac{m^2}{\tau_2} }$, potentially as low as $O(m \sqrt{\tau})$. However, in the worst-case scenario, $\| \hat{B}_{n,\perp}^\top \theta_n \|$ can be as large as $\| \theta_n \|$, leading to a trivial linear regret bound. Thus, the effectiveness of this algorithm critically depends on selecting an appropriate subspace $\hat{B}_n$ as input. The proof of Lemma~\ref{lem:ext_procedure} can be found in Appendix~\ref{appendix:seq_rep_upper}.

\paragraph{Upper-Level Strategy.} For the upper level, we introduce Algorithm~\ref{alg:baron}, which decides (1) when to engage in meta-exploration and (2) which subspace to utilize during meta-exploitation.

Regarding (1), for each task, the learner chooses to perform meta-exploration with a probability $p$ (line \ref{alg:boss-line-exr}) or to meta-exploit using the current online estimate of the subspace, $\hat{B}_n$ (line \ref{alg:boss-line-ext}).

Regarding (2), we propose to select the subspace $\hat{B}_n$ using a subspace selection algorithm $\Gcal$, as shown in line \ref{alg:boss-line-svd}.

\begin{algorithm}[t]
\caption{Meta-Exploration Subroutine}
\begin{algorithmic}[1]

\STATE \textbf{Input:} Current task index $n$, exploration duration $\tau_1$

\FOR{time step $t \leftarrow 1$ to $\tau_1$} \label{alg:meta-exr-0}
\STATE Choose action $A_{n, t} = \lambda_0 e_{i_t}$,
where $i_t = (t \mod d) + 1$, 
and observe the resulting reward $r_{n, t}$ \label{alg:meta-exr-1}
\ENDFOR

\STATE Compute the estimated task parameter $\hat{\theta}_n := \argmin_{\theta \in \RR^d} \frac{1}{\tau_1} \sum _{t=1}^{\tau_1} (\inner{A_{n, t}}{\theta} - r_{n, t})^2$ \label{alg:meta-exr-2}

\FOR{time step $t \leftarrow \tau_1 +1$ to $\tau$}
\STATE Select action $A_{n, t} \leftarrow \arg \max_{a \in \Acal} \inner{a}{\hat{\theta}_n}$ \label{alg:meta-exr-3}
\ENDFOR
\end{algorithmic}
\label{alg:exr_procedure}
\end{algorithm}

\begin{algorithm}[t]
\caption{Meta-Exploitation Subroutine}
\begin{algorithmic}[1]
\STATE \textbf{Input:} Current task index $n$, exploration length $\tau_2$, and the estimated orthonormal basis of the subspace $\hat{B}_n \in \RR^{d \times m}$

\FOR{time step $t \leftarrow 1$ to $\tau_2$} \label{alg:meta-ext-0}
\STATE \label{alg:meta-ext-1} Choose action $A_{n, t} = \lambda_0\hat{B}_n(:, i_t)$, where $i_t = (t \mod m) + 1$,

and observe the resulting reward $r_{n, t}$ 
\ENDFOR
\STATE \label{alg:meta-ext-2} Compute the estimated task vector $\hat{w}_n := \argmin_{w \in \RR^m} \frac{1}{\tau_2} \sum _{t=1}^{\tau_2} (\inner{A_{n, t}}{\hat{B}_nw} - r_{n, t})^2$  
\STATE Obtain $\hat{\theta}_n := \hat{B}_n\hat{w}_n$

\FOR{time step $t \leftarrow \tau_2 +1$ to $\tau$}
\STATE Select action $A_{n, t} \leftarrow \arg \max_{a \in \Acal} \inner{a}{\hat{\theta}_n}$ \label{alg:meta-ext-3}
\ENDFOR
\end{algorithmic}
\label{alg:ext_procedure}
\end{algorithm}

\section{Upper bound}
\label{appendix:seq_rep_upper}

\begin{lemma}\label{lem:exr_procedure}
Let $\tau_1 \geq d$.
Consider running Algorithm~\ref{alg:exr_procedure} on task $n$ with an exploration length of $\tau_1$. Then, there exist positive constants $c_1$ and $c_2$, whose values depend on $\lambda_0, \theta_{\max}, \theta_{\min}$, and $M$, such that the following hold:
\begin{enumerate}[leftmargin=*]
    \item The regret incurred on task $n$ over $\tau$ time steps satisfies the bound $R_{\Exr}^n \leq c_1 \cdot \rbr{ \tau_1 + \frac{\tau d^2}{\tau_1} }$.
    \item With a probability of at least $1-\delta$, the estimation error of the parameter vector $\hat{\theta}_n$ from the true parameter vector $\theta_n$ is bounded by $\| \hat{\theta}_n - \theta_n \| \leq c_2 \cdot d \sqrt{ \frac{\ln(d/\delta)}{\tau_1} } =: \alpha$, where $\delta := \frac{d^2}{N \tau_1}$.
\end{enumerate}
\end{lemma}

\begin{proof}
    The proof of this lemma can be found in \cite{duong2024beyond}'s Lemma 3.
\end{proof}

\begin{lemma}\label{lem:ext_procedure}
Let $\tau_2\geq m$.
Consider running Algorithm~\ref{alg:ext_procedure} on task $n$, utilizing an input subspace $\hat{B}_n$ and an exploration duration of $\tau_2$. Then, there exists a positive constant $c$, dependent on $\lambda_0, \theta_{\max}, \theta_{\min}$, and $M$, such that the cumulative regret on task $n$ is bounded by:
\[
R_\tau^n \leq c \cdot \rbr{ \tau_2 + \tau \cdot \rbr{ \frac{m^2}{\tau_2} + \| \hat{B}_{n,\perp}^\top \theta_n \|_2^2} }.
\]
\end{lemma}
\begin{proof}
    The proof of this lemma can be found in \cite{duong2024beyond}'s Lemma 4.
\end{proof}

\label{appendix:upper_bound}

\begin{lemma}
    Let $R_{\Ext}$ be the expected cumulative regret of all tasks running the Meta-Exploitation routine in Algorithm \ref{alg:ext_procedure}, in which the subspace chosen at each step is selected from algorithm $\Gcal$, with the competitive ratio $(b,c)$. Then: 
    \[
    R_{\Ext} \leq \tilde{O} \rbr{ N \tau_2 + N \tau \frac{m^2}{\tau_2} + b\tau N\frac{d^2}{\tau_1}+ \tau \frac{c}{p}}
    \]
    \label{lem:cum_cost}

\end{lemma}

\begin{proof}
Let $P_n=I-\hat B_n\hat B_n^\top$ and $P_B=I-BB^\top$.
Write $x_n$ for the clipped EXR estimate when $Z_n=1$,
and set $x_n=0$ when $Z_n=0$. Define
$\Delta_n=x_n-Z_n\theta_n$.

Each coordinate is explored at least
$\lfloor\tau_1/d\rfloor\geq\tau_1/(2d)$ times.
Since the noise has variance at most one, the raw EXR
least-squares estimate satisfies
\[
\EE\!\left[
\|\hat\theta_n-\theta_n\|_2^2\mid Z_n=1
\right]
\leq \frac{2d^2}{\lambda_0^2\tau_1}
=:v.
\]
Projection onto the unit ball cannot increase distance
to $\theta_n$, since $\|\theta_n\|_2\leq1$. Hence
\[
\EE\|\Delta_n\|_2^2\leq pv.
\]
Moreover, $P_B\theta_n=0$ implies
$\|P_Bx_n\|_2^2\leq\|\Delta_n\|_2^2$.

The PCA input sequence depends only on the fixed task
parameters, the exploration coins, and the EXR noise,
and is independent of $\Gcal$'s internal randomness.
Conditioning on this sequence and applying the expected
competitive guarantee against the true subspace gives
\begin{align*}
\EE\sum_{n=1}^N\|P_nx_n\|_2^2
&\leq b\,\EE\sum_{n=1}^N\|P_Bx_n\|_2^2+c\\
&\leq bNpv+c.
\end{align*}

Set $q_n=\|P_n\theta_n\|_2^2$. Since
$Z_n\theta_n=x_n-\Delta_n$, 
\[
Z_nq_n
\leq 2\|P_nx_n\|_2^2+2\|\Delta_n\|_2^2.
\]
The subspace $\hat B_n$ is chosen before the fresh
Bernoulli coin, so $\EE[Z_nq_n]=p\EE[q_n]$.
Taking expectations and summing therefore yields
\[
\sum_{n=1}^N\EE[q_n]
\leq 2(b+1)Nv+\frac{2c}{p}.
\]

Applying Lemma~\ref{lem:ext_procedure} conditionally
on the selected subspace and summing the expected
regret contributed by the EXT tasks, we obtain
\begin{align*}
R_{\Ext}
&\leq O\!\left(
N\tau_2+\frac{N\tau m^2}{\tau_2}
+\tau\sum_{n=1}^N\EE[q_n]
\right)\\
&\leq O\!\left(
N\tau_2+\frac{N\tau m^2}{\tau_2}
+\frac{bN\tau d^2}{\tau_1}
+\frac{\tau c}{p}
\right),
\end{align*}
where the last step uses $b\geq1$.
\end{proof}

\upperBoundThm*

\begin{proof}
Define $R_{\Exr}$ as the expected cumulative regret of all meta-exploration (EXR) subroutines running Algorithm \ref{alg:exr_procedure}. Then, we have: 

\begin{align*}
    R_\tau &=  R_{\Exr} + R_{\Ext}\\
    &\leq \tilde{O} \rbr{ \rbr{\tau_1 + \tau \cdot \frac{d^2}{\tau_1}} Np +R_{\Ext}} \tag{Lemma \ref{lem:exr_procedure} }\\
    &\leq \tilde{O} \rbr{ Np\tau_1 + Np \tau \frac{d^2}{\tau_1} +  N \tau_2 + N \tau \frac{m^2}{\tau_2} + b\tau N\frac{d^2}{\tau_1}+ \tau \frac{c}{p} } \tag{Lemma \ref{lem:cum_cost}}\\
    &= \tilde{O} \rbr{Nm\sqrt{\tau}+ Np\tau_1 + Np \tau \frac{d^2}{\tau_1} + b\tau N\frac{d^2}{\tau_1}+ \tau \frac{c}{p}} \tag{$\tau_2=m\sqrt{\tau}$}\\
    &\leq \tilde{O}\rbr{Nm \sqrt{\tau} +  N p \tau_1+ b\tau N\frac{d^2}{\tau_1}+ \tau \frac{c}{p} }\\
    &\leq \tilde{O}\rbr{Nm \sqrt{\tau}+ \frac{\tau c}{p}  +  \II(bd^2 \geq p\tau) (N p \tau + bNd^2 ) +  N p d \sqrt{\frac{b\tau}{p}}  + b\tau N\frac{d^2}{d \sqrt{\frac{b\tau}{p}}}} \tag{Choose 
    $\tau_1 =  \min \rbr{d \sqrt{\frac{b\tau}{p}}, \tau} $}\\
    &\leq \tilde{O}\rbr{Nm \sqrt{\tau}+ \frac{\tau c}{p} +  \II(bd^2 \geq p\tau)bNd^2  +  N  d \sqrt{bp\tau}}\\
    &\leq \tilde{O}\rbr{Nm \sqrt{\tau} + bNd^2+ \frac{\tau c}{p}  +   N  d \sqrt{bp\tau}}\\
    &\leq \tilde{O}\rbr{Nm \sqrt{\tau}+ bNd^2 +  b^{\frac13}c^{\frac13} N^{\frac{2}{3}} \tau^{\frac{2}{3}} d^{\frac{2}{3}}  +\II(\tau c^2 \geq bN^2 d^2)(\tau c + N d \sqrt{b\tau}) }\tag{Choose $p=\min \sbr{\rbr{\frac{\tau b^2}{bN^2 d^2}}^{\frac{1}{3}}, 1}$}\\
    &\leq \tilde{O}\rbr{Nm \sqrt{\tau}+ b^{\frac13}c^{\frac13} N^{\frac{2}{3}} \tau^{\frac{2}{3}} d^{\frac{2}{3}} + bNd^2 +\tau c }
    \end{align*}
\end{proof}

\subsection{Corollary \ref{cor:upper_bound_wk}}
\upperBoundCor*
\label{appendix:corollary}

\begin{proof}
Use uniform initialization and learning rate
$\eta=\log 2$. By \cite{warmuth2008randomized}'s
Theorem~6, for every fixed input sequence with norms at most one,
\[
\EE_{\Gcal}[L_{\Gcal}]
\leq
2\log(2)\,L^*
+2(d-m)\log\frac{d}{d-m},
\]
where $L^*$ is the minimum cumulative reconstruction
loss over fixed rank-$m$ subspaces.
Since $m\leq d/2$,
\[
2\log 2<1.5,
\qquad
(d-m)\log\frac{d}{d-m}
\leq m\log\frac{d}{m}.
\]
Thus $\Gcal$ has expected competitive ratio
$(1.5,2m\log(d/m))$.
Substituting these parameters into
Theorem~\ref{thm:upper_bound} proves the claim.
\end{proof}
\section{Lower bound}

\label{appendix:lower_bound}
In this section, we provide a lower bound for the Sequential Representation Learning for Multi-task Linear Bandit in Theorem \ref{thm:lower_bound}. This lower bound was given in \citep{qin2022non}, but there was no proof. In this work, for completeness, we provide a proof in Theorem \ref{thm:lower_bound}.

\begin{restatable}{theorem}{lowerBoundThm}
    The lower bound for the Sequential Representation Learning for Multi-task Linear Bandit is:
    \[
     R_\tau \geq\tilde{\Omega}\rbr{Nm \sqrt{\tau}+d \sqrt{m \tau N}}.
    \]
    \label{thm:lower_bound}
\end{restatable}

When $N$ is large and there's no restriction on the task's parameters, our regret upper bound in \eqref{eqn:meta-regret-bound}
matches this lower bound.

\begin{proof}

    Following the construction in \citep{yang2020impact}, we prove the two terms separately:
    \begin{enumerate}
        \item By Lemma~\ref{lem:seq_Lin_Bandit_lower_bound}, there exists an $N$-task linear bandit problem in $\RR^m$ with horizon $\tau$, action set $\Acal = \cbr{x: \nbr{x} \le 1}$, and parameters $(w^1, \ldots, w^N)$ such that $\sum_{n=1}^N R^n(\Acal, w^n) \ge \Omega \rbr{Nm\sqrt{\tau}}$. Fix any semi-orthogonal matrix $B \in \RR^{d \times m}$. We embed this problem into a fixed $m$-dimensional subspace of $\RR^d$. The $\Omega \rbr{Nm\sqrt{\tau}}$ lower bound remains valid.

        \item For the second term, 
        it follows from Lemma~\ref{lem:seq_Lin_Bandit_lower_bound} that there exists an $m$-task linear bandit problem in $\RR^d$ with horizon $\frac{N\tau}{m}$, action set $\Acal = \cbr{x: \nbr{x} \le 1}$, and parameters $(\theta^1, \ldots, \theta^m)$ such that $\sum_{n=1}^m R^n(\Acal, \theta^m) \ge \Omega \rbr{d\sqrt{{m\tau N}}}$. This instance can be regarded as an $N$-task linear bandit problem where the underlying parameters lie in an $m$-dimensional subspace, and each task has a horizon of $\tau$. To see this, one can group the $N$ tasks into $m$ periods, such that each period comprises $N/m$ tasks and spans $N\tau/m$ rounds. Within each period, the tasks share a common parameter. Since there are only $m$ parameters, they lie in an $m$-dimensional subspace of $\RR^d$.
        
    \end{enumerate}

\end{proof}

From Section \ref{sec:seq_bandit_prob}, we have $r^n_t = \inner{a^n_t}{\theta_n} + \eta_t^n$, where $\eta_t^n \sim \Ncal(0,1)$.

The meta-regret of a policy is:
\[
\sum_{n=1}^N R^n(\Acal^n, \mu^n) = \tau \sum_{n=1}^N \max_{a \in \Acal^n} \inner{a}{\theta_n} - \sum_{n=1}^N \sum_{t=1}^\tau \EE \sbr{r^n_t}, 
\]
where the expectation is taken with respect to $\PP$, which indicates the measure on outcomes induced by the interaction on the fixed policy and the Gaussian bandit parameterised by $\theta_n$.

\begin{lemma}

    For any $N, \tau, l$, and action space $\Acal = \cbr{x \in \RR^l: \|x\|_2 \leq 1}$, for any algorithm $\sigma$, there exists a $N$-task, horizon-$\tau$ multitask bandit instance $\Phi = \rbr{\phi^1, \cdots, \phi^N \mid \phi^s \in \RR^l, \; s \in [N]}$ that satisfies Assumption~\ref{assum:rep}, such that $\sum_{n=1}^N R^n_\tau(\Acal, \Phi, \sigma) \geq \frac{Nl\sqrt{\tau}}{32\sqrt{3}}$

\label{lem:seq_Lin_Bandit_lower_bound}
\end{lemma}
\begin{proof}
    Our proof is inspired by~\cite{lattimore2020bandit}, which we extend to the sequential multitask setting.
    
    In the following proof, we denote $R^n(\Phi) =R^n(\phi^n) = R^n_\tau(\Acal, \Phi, \sigma)$

    Fix $n \in [N]$ and $i \in [l]$. Let $\varepsilon = \frac{1}{8\sqrt{3}} \sqrt{\frac{l}{\tau}}$

    and $\Phi \in \cbr{\pm \varepsilon}^{lN}$ and define $\tau^n(i) = \tau \wedge \min \cbr{t: \sum_{s=1}^t \sbr{a_s^n(i)}^2 \geq \frac{\tau}{l}}$, where $a^n_t(i)$ is the value at dimension $i$ of $a^n_t$. 
    
    By Lemma \ref{lem:reg_def}, the regret of task $n$ given the environment $\Phi$ is:
    \[
    R^n(\Phi) \geq \frac{\varepsilon \sqrt{l}}{2} \sum_{i=1}^l \EE_{\Phi} \sbr{\sum_{t=1}^{\tau^n(i)} \rbr{\frac{1}{\sqrt{l}} - a^n_t(i) \: \sign(\phi^n(i))}^2}
    \]

For $x \in \cbr{\pm1}$, define $U^n(i,x) = \sum_{t=1}^{\tau^n(i)}\rbr{\frac{1}{\sqrt{l}} - a^n_t(i)x}^2$ and let $\Phi = \rbr{\phi^1, \cdots, \phi^N}$ and $\Phi^{-,n,i}= \rbr{\phi^{1'}, \cdots, \phi^{N'}}$ such that $\phi^{s'} = \phi^s$ for all $s \in [n-1] \cup [n+1, N]$, $\phi^{n'}(s) = \phi^n(s)$ for all $s \in [l] \setminus \cbr{i}$, and $\phi^{n'}(i) = -\phi^n(i)$. Assume without loss of generality that $\phi^n(i) > 0$. 

Let $\PP$ and $\PP'$ be the laws of $U^n(i,1)$ with respect to the bandit/learner interaction measure induced by $\Phi$ and $\Phi^{-,n,i}$, respectively. Let $\Fcal_t^j=\sigma( r_1^j, a_1^j, \ldots,  r_t^j, a_t^j, \cbr{r_1^s, a_1^s, \ldots, r_T^s, a_T^s}_{s=1}^{j-1})$ 
Then, $\tau^n(i)$ is an $(\Fcal_{t}^n)_{t=1}^\tau$-measurable stopping time.

We have:
\begin{align*}
    U^n(i,1) &= \sum_{t=1}^{\tau^n(i)}\rbr{\frac{1}{\sqrt{l}} - a^n_t(i)}^2\\
    &\leq 2\sum_{t=1}^{\tau^n(i)}\frac{1}{l} + 2\sum_{t=1}^{\tau^n(i)} a^n_t(i)^2\\
    &\leq \frac{4\tau}{l} + 2 \tag{By definition of $\tau^n(i)$}
\end{align*}

Denote $\mathcal{X}^j_t = \cbr{r_1^j, a_1^j, \ldots,  r_t^j, a_t^j, \cbr{r_1^s, a_1^s, \ldots, r_T^s, a_T^s}_{s=1}^{j-1}}$. Then,

    \begin{align*}
         \EE_{\Phi} \sbr{ U^n(i,1) } -  \EE_{\Phi^{-,n,i}} \sbr{ U^n(i,1) } &= \int_{x} U^n(i,1) d\PP(x) - \int_{x} U^n(i,1) d\PP'(x) \\
        &\geq -\rbr{\frac{4\tau}{l} + 2}  \left \| \PP   - \PP'  \right \|_1 \tag{$\ell_1/\ell_\infty$ H\"older's inequality}\\
        &\geq -\rbr{\frac{4\tau}{l} + 2}  \sqrt{\frac12 D(\PP', \PP)}\\ \tag{Pinsker’s inequality}\\
        &\geq -\varepsilon \rbr{\frac{4\tau}{l} + 2}  \sqrt{\EE_{\Phi^{-,n,i}} \sbr{\sum_{t=1}^{\tau^n(i)} (a^n_t(i))^2}}\tag{Lemma \ref{lem:seq_Div_Dec_linear} below 
        }\\
        &\geq -\varepsilon\rbr{\frac{4\tau}{l} + 2}  \sqrt{\frac{\tau}{l}+1} \tag{By def of $\tau^n(i)$}\\
        &\geq -\frac{8\sqrt{3}\varepsilon \tau}{l} \sqrt{\frac{\tau}{l}} \tag{Assume that $d\leq 2\tau$}
    \end{align*}

We have:
\begin{align*}
    \EE_{\Phi^{-,n,i}} \sbr{ U^n(i,-1) } &= \EE_{\Phi^{-,n,i}} \sbr{ U^n(i,1) +U^n(i,-1) } - \EE_{\Phi^{-,n,i}} \sbr{ U^n(i,1) }\\
    \implies \EE_{\Phi} \sbr{ U^n(i,1) } + \EE_{\Phi^{-,n,i}} \sbr{ U^n(i,-1) } &\geq \EE_{\Phi^{-,n,i}} \sbr{ U^n(i,1) +U^n(i,-1) } +\EE_{\Phi} \sbr{ U^n(i,1) } - \EE_{\Phi^{-,n,i}} \sbr{ U^n(i,1) }\\
    &\geq \EE_{\Phi^{-,n,i}} \sbr{ U^n(i,1) +U^n(i,-1) } -\frac{8\sqrt{3}\varepsilon \tau}{l} \sqrt{\frac{\tau}{l}}\\
    &= 2\EE_{\Phi^{-,n,i}} \sbr{\frac{\tau^n(i)}{l} + \sum_{t=1}^{\tau^n(i)} (a^n_t(i))^2} -\frac{8\sqrt{3}\varepsilon \tau}{l} \sqrt{\frac{\tau}{l}}\tag{$U^n(i,x) = \sum_{t=1}^{\tau^n(i)}\rbr{\frac{1}{\sqrt{l}} - a^n_t(i)x}^2$}\\
    &\geq \frac{2\tau}{l} -\frac{8\sqrt{3}\varepsilon \tau}{l} \sqrt{\frac{\tau}{l}}\tag{By definition of $\tau^n(i)= \tau \wedge \min \cbr{t: \sum_{s=1}^t \sbr{a_s^n(i)}^2 \geq \frac{\tau}{l}}$}\\
    &= \frac{\tau}{l} \tag{$\varepsilon = \frac{1}{8\sqrt{3}} \sqrt{\frac{l}{\tau}}$}
\end{align*}

Following~\cite{lattimore2020bandit}, proof of Theorem 24.2, using the randomization hammer, for the $R^n( \Phi)$ inequality above from Lemma \ref{lem:reg_def}, we have: 

\begin{align*}
    \sum_{\Phi \in \cbr{\pm \varepsilon}^{lN}} \sum_{n=1}^N R^n(\Phi) &\geq \frac{\varepsilon \sqrt{l}}{2} \sum_{n=1}^N \sum_{i=1}^l \sum_{\Phi \in \cbr{\pm \varepsilon}^{lN}} \EE_{\Phi} \sbr{\sum_{t=1}^{\tau^n(i)}  \rbr{\frac{1}{\sqrt{l}} - a^n_t(i) \: \sign(\phi^n(i))}^2}\\
    &= \frac{\varepsilon \sqrt{l}}{2} \sum_{n=1}^N \sum_{i=1}^l \sum_{\Phi \in \cbr{\pm \varepsilon}^{lN}} \EE_{\Phi} \sbr{U^n(i, \sign(\phi^n(i)))}\tag{By definition of $U^n(\cdot)$}\\
    &= \frac{\varepsilon \sqrt{l}}{2} \sum_{n=1}^N \sum_{i=1}^l \sum_{\cbr{\Phi \setminus \cbr{\phi^n}} \in \cbr{\pm \varepsilon}^{l(N-1)}}
    \sum_{\cbr{\phi^n(j)}_{ j \in [l] \setminus \cbr{i}} \in \cbr{\pm \varepsilon}^{l-1}}
    \sum_{\phi^n(i) \in \pm \varepsilon} \EE_{\Phi} \sbr{U^n(i, \sign(\phi^n(i)))}\\
    &\geq \frac{\varepsilon \sqrt{l}}{2} \sum_{n=1}^N \sum_{i=1}^l
    \sum_{\cbr{\Phi \setminus \cbr{\phi^n}} \in \cbr{\pm \varepsilon}^{l(N-1)}}
    \sum_{\cbr{\phi^n(j)}_{j \in [l] \setminus \cbr{i}} \in \cbr{\pm \varepsilon}^{l-1}} \frac{\tau}{l}\tag{From above}\\
    &= 2^{Nl-2} N\tau \varepsilon \sqrt{l} \tag{Since $|\cbr{\phi^n(j)}_{j \in [l] \setminus \cbr{i}}| = 2^{l-1}$ and $|\cbr{\Phi \setminus \cbr{\phi^n}}|=2^{l(N-1)}$}
\end{align*}

Hence, there exists a $\Phi \in \cbr{\pm \varepsilon}^{lN}$ such that $\sum_{n=1}^N  R^n( \Phi) \geq \frac{N\tau \varepsilon \sqrt{l}}{4} = \frac{Nl\sqrt{\tau}}{32\sqrt{3}}$
\end{proof}

\begin{lemma}

    For any $N, \tau, l$, and action space $\Acal = \cbr{x \in \RR^l: \|x\|_2 \leq 1}$, for any algorithm $\sigma$, there exists a $N$-task, horizon-$\tau$ multitask bandit instance $\Phi = \rbr{\phi^1, \cdots, \phi^N \mid \phi^s \in \RR^l, \; s \in [N]}$ that satisfies Assumption~\ref{assum:rep}. Assume that $l \leq 2 \tau$, let $\phi^n \in \cbr{\pm \varepsilon}^l$, and define $\tau^n(i) = \tau \wedge \min \cbr{t: \sum_{s=1}^t \sbr{a_s^n(i)}^2 \geq \frac{\tau}{l}}$, where $a^n_t(i)$ is the value at dimension $i$ of $a^n_t$.
    Then, the regret at task $n$ is:
    \[
   R^n_\tau(\Acal, \Phi, \sigma) \geq \frac{\varepsilon \sqrt{l}}{2} \sum_{i=1}^l \EE_{\Phi} \sbr{\sum_{t=1}^{\tau^n(i)} \rbr{\frac{1}{\sqrt{l}} - a^n_t(i) \: \sign(\phi^n(i))}^2}
    \]
    \label{lem:reg_def}
\end{lemma}

\begin{proof}

In the following proof, we denote $R^n(\Phi) =R^n(\phi^n) = R^n_\tau(\Acal, \Phi, \sigma)$

\begin{align*}
    R^n(\phi^n) &= \EE_{\Phi} \sbr{\sum_{t=1}^\tau (a^n_* - a^n_t)^\top \phi^n}\\
    &= \EE_{\Phi} \sbr{\sum_{t=1}^\tau \|\phi^n\| - (a^n_t)^\top \phi^n} \tag{$\frac{\phi^n}{\|\phi^n\|} = \argmax_{a\in \Acal} a^\top \phi^n $}\\
    &= \varepsilon \EE_{\Phi} \sbr{\sum_{t=1}^\tau \sum_{i=1}^l \rbr{\frac{1}{\sqrt{l}} - a^n_t(i) \: \sign(\phi^n(i))}} \tag{$\|\phi^n\| = \varepsilon \sqrt{l}$ and $\phi^n(i) = \varepsilon \: \sign(\phi^n(i))$}\\
    &= \varepsilon \EE_{\Phi} \sbr{\sum_{t=1}^\tau \sum_{i=1}^l \rbr{\frac{1}{2\sqrt{l}} - a^n_t(i) \: \sign(\phi^n(i))} +\sum_{t=1}^\tau\frac{\sqrt{l}}{2}}\\
    &\geq \varepsilon \EE_{\Phi} \sbr{\sum_{t=1}^\tau \sum_{i=1}^l \rbr{\frac{1}{2\sqrt{l}} - a^n_t(i) \: \sign(\phi^n(i))} +\frac{\sqrt{l}}{2}\sum_{t=1}^\tau \|a^n_t\|_2^2} \tag{$\|a^n_t\|^2_2 \leq 1$ by definition of $\Acal$}\\
    &= \varepsilon \EE_{\Phi} \sbr{\sum_{t=1}^\tau \sum_{i=1}^l \rbr{\frac{1}{2\sqrt{l}} - a^n_t(i) \: \sign(\phi^n(i))} + \frac{\sqrt{l}}{2}\sum_{t=1}^\tau\sum_{i=1}^l \rbr{a^n_t(i)}^2}\\
    &= \varepsilon \EE_{\Phi} \sbr{\sum_{t=1}^\tau \sum_{i=1}^l \rbr{\frac{1}{2\sqrt{l}} - a^n_t(i) \: \sign(\phi^n(i)) + \frac{\sqrt{l}}{2} \rbr{a^n_t(i)}^2}}\\
    &= \frac{\varepsilon \sqrt{l}}{2} \EE_{\Phi} \sbr{\sum_{t=1}^\tau \sum_{i=1}^l \rbr{\frac{1}{l} - \frac{2}{\sqrt{l}}a^n_t(i) \: \sign(\phi^n(i)) + \rbr{a^n_t(i) \sign(\phi^n(i))}^2}}\\
    &= \frac{\varepsilon \sqrt{l}}{2} \EE_{\Phi} \sbr{\sum_{t=1}^\tau  \sum_{i=1}^l \rbr{\frac{1}{\sqrt{l}} - a^n_t(i) \: \sign(\phi^n(i))}^2}\\
    &\geq \frac{\varepsilon \sqrt{l}}{2} \sum_{i=1}^l \EE_{\Phi} \sbr{\sum_{t=1}^{\tau^n(i)} \rbr{\frac{1}{\sqrt{l}} - a^n_t(i) \: \sign(\phi^n(i))}^2}
\end{align*}
\end{proof}

\begin{lemma}[Sequential multitask Divergence decomposition for Linear bandit with Stopping time]

    Let $\tau^n(i)$ be a stopping time for $i \in [l]$ and $n \in [N]$. For $a^n_t$, the action taken at task $n$ and step $t$, let $a^n_t(i)$ be the value at dimension $i$. Define $\Phi = \cbr{\phi^s \mid \phi^s \in \RR^l}_{s=1:N} \in \cbr{\pm \varepsilon}^{lN}$ and $\Phi' = \cbr{\phi^{1'}, \cdots, \phi^{N'}}$ such that $\phi^{s'} = \phi^s$ for all $s \in [n-1] \cup [n+1, N]$, $\phi^{n'}(s) = \phi^n(s)$ for all $s \in [l] \setminus i$, and $\phi^{n'}(i) = -\phi^n(i)$. 
    For $x \in \cbr{\pm1}$, define $U^n(i,x) = \sum_{t=1}^{\tau^n(i)}\rbr{\frac{1}{\sqrt{l}} - a^n_t(i)x}^2$ and let $\PP$ and $\PP'$ be the laws of $U^n(i,1)$ with respect to the bandit/learner interaction measure induced by $\Phi = \cbr{\phi^s}_{s=1:N}$ and $\Phi'= \cbr{\phi^{s'}}_{s=1:N}$, respectively. Define $\Xcal_t^n=( r_1^n, a_1^n, \ldots,  r_t^n, a_t^n, \cbr{r_1^s, a_1^s, \ldots, r_T^s, a_T^s}_{s=1}^{n-1})$ as the interaction history up to step $t$ of task $n$.
    
    Then:
    \[
    D(\PP', \PP) \le 2\varepsilon^2 \EE_{\PP'} \sbr{\sum_{t=1}^{\tau^n(i)} (a^n_t(i))^2}
    \]
\label{lem:seq_Div_Dec_linear}

\end{lemma}

\begin{proof}

Following the Stopping-Time Version of Divergence Decomposition for General Action Spaces in Lemma
\ref{lem:div_decom_stop_gen_act}, we do the same for the multi-task bandit setting:
    
Let $L_{\tau^n(i)}^n$ be the likelihood ratio of $\mathbb{P}_{ \mathcal{F}_{\tau^n(i)}^n}$, with respect to $\mathbb{P}'_{ \mathcal{F}_{\tau^n(i)}^n}$, restricted to the stopped $\sigma$-algebra $\mathcal{F}_{\tau^n(i)}^n$. 
Let $P^n = (P^n_a)_{a \in \mathcal{A}}$ and $P^{n'} = (P^{n'}_a)_{a \in \mathcal{A}}$, where $\mathcal{A}$ is a general action space, describe the two bandit environments at task $n$. 
Assuming the measures are mutually absolutely continuous, the likelihood ratio is:
$$
L_{\tau^n(i)}^n = \frac{d\mathbb{P}_{ \mathcal{F}_{\tau^n(i)}^n}}{d\mathbb{P}'_{ \mathcal{F}_{\tau^n(i)}^n}} = \rbr{\prod_{j=1}^{n-1} \prod_{t=1}^T \frac{dP_{a^j_t}(X_t^j)}{dP'_{a^j_t}(X_t^j)}} \cdot \rbr{\prod_{t=1}^{\tau^n(i)} \frac{dP_{a^n_t}(X_t^n)}{dP'_{a^n_t}(X_t^n)}}
$$

Then, we have:
\begin{align*}
    \mathrm{D}(\mathbb{P}_{ \mathcal{F}_{\tau^n(i)}^n}, \mathbb{P}'_{ \mathcal{F}_{\tau^n(i)}^n}) &= \mathbb{E}_{\mathbb{P}}\left[\log L_{\tau^n(i)}^n\right]\tag{By definition}\\
    &= \mathbb{E}_{\mathbb{P}}\left[ \sum_{j=1}^{n-1} \sum_{t=1}^T \log \frac{dP_{a^j_t}(X_t^j)}{dP'_{a^j_t}(X_t^j)} + \sum_{t=1}^{\tau^n(i)} \log \frac{dP_{a^n_t}(X_t^n)}{dP'_{a^n_t}(X_t^n)} \right]\\
    &= \sum_{j=1}^{n-1} \sum_{t=1}^T \mathbb{E}_{\mathbb{P}}\left[  \log \frac{dP_{a^j_t}(X_t^j)}{dP'_{a^j_t}(X_t^j)} \right] + \sum_{t=1}^T \mathbb{E}_{\mathbb{P}}\left[ \mathbb{I}\{t \le \tau^n(i)\} \log \frac{dP_{a^n_t}(X_t^n)}{dP'_{a^n_t}(X_t^n)} \right]\tag{Move the sum out when $\tau$ is a r.v.}\\
    &= \sum_{j=1}^{n-1} \sum_{t=1}^T \mathbb{E}_{\mathbb{P}}\left[  \mathbb{E}_{\mathbb{P}}\left[\log \frac{dP_{a^j_t}(X_t^j)}{dP'_{a^j_t}(X_t^j)} \bigg| \mathcal{F}_{t-1} \right]\right] +  \sum_{t=1}^T \mathbb{E}_{\mathbb{P}}\left[  \mathbb{E}_{\mathbb{P}}\left[\mathbb{I}\{t \le \tau^n(i)\} \cdot \log \frac{dP_{a^n_t}(X_t^n)}{dP'_{a^n_t}(X_t^n)} \bigg| \mathcal{F}_{t-1} \right] \right]\tag{Tower property}\\
    &= \sum_{j=1}^{n-1} \sum_{t=1}^T \mathbb{E}_{\mathbb{P}}\left[  \mathbb{E}_{\mathbb{P}}\left[\log \frac{dP_{a^j_t}(X_t^j)}{dP'_{a^j_t}(X_t^j)} \bigg| \mathcal{F}_{t-1} \right]\right] + \sum_{t=1}^T \mathbb{E}_{\mathbb{P}}\left[ \mathbb{I}\{t \le \tau^n(i)\} \cdot \mathbb{E}_{\mathbb{P}}\left[ \log \frac{dP_{a^n_t}(X_t^n)}{dP'_{a^n_t}(X_t^n)} \bigg| \mathcal{F}_{t-1} \right] \right] \tag{$\tau^n(i)$ is an $(\Fcal_t^n)$-stopping time, then $\mathbb{I}\{\tau^n(i) > t-1\}$ is $\Fcal_{t-1}^n$ measurable}\\
    &= \sum_{j=1}^{n-1} \sum_{t=1}^T \mathbb{E}_{\mathbb{P}}\left[  \mathbb{E}_{\mathbb{P}}\left[\mathrm{D}(P_{a^j_t}, P'_{a^j_t})  \bigg| \mathcal{F}_{t-1} \right]\right] +\sum_{t=1}^T \mathbb{E}_{\mathbb{P}}\left[ \mathbb{I}\{t \le \tau^n(i)\} \cdot\mathbb{E}_{\mathbb{P}}\left[ \mathrm{D}(P_{a^n_t}, P'_{a^n_t}) \bigg| \mathcal{F}_{t-1} \right] \right] \tag{By definition}\\
    &= \mathbb{E}_{\mathbb{P}}\left[ \sum_{j=1}^{n-1} \sum_{t=1}^{T} \mathrm{D}(P_{a^j_t}, P'_{a^j_t}) + \sum_{t=1}^{\tau^n(i)} \mathrm{D}(P_{a^n_t}, P'_{a^n_t}) \right] \tag{Tower property}\\
\end{align*}

Since $U^n(i,x)$ is $\mathcal{F}_{\tau^n(i)}^n$-measurable, it is a post-processing of the history from task $1$ up to step $\tau^n(i)$ of task $n$. By the Data Processing Inequality for KL divergence, we have:
    $$
    \mathrm{D}(\mathbb{P}, \mathbb{P}') \le \mathrm{D}(\mathbb{P}_{\mathcal{F}^n_{\tau^n(i)}}, \mathbb{P}'_{ \mathcal{F}^n_{\tau^n(i)}})
    $$

Combining with the result above (and switching the order of the arguments), we have:
\begin{align*}
    \mathrm{D}(\mathbb{P}', \mathbb{P})  &\le \mathbb{E}_{\mathbb{P}'}\left[ \sum_{s=1}^{n-1} \sum_{t=1}^{T} \mathrm{D}(P'_{a^s_t}, P_{a^s_t}) + \sum_{t=1}^{\tau^n(i)} \mathrm{D}(P'_{a^n_t}, P_{a^n_t}) \right]\\
    &= \mathbb{E}_{\mathbb{P}'}\left[\sum_{t=1}^{\tau^n(i)} \mathrm{D}(P'_{a^n_t}, P_{a^n_t}) \right]
\end{align*}

The last equality holds because $\PP' (x^s_t \mid \Xcal_{t-1}^s) = \PP (x^s_t \mid \Xcal_{t-1}^s)\; \forall s \in [n-1]$ since the two environments are similar to each other. 

    Hence:

\begin{align*}
    \mathrm{D}(\mathbb{P}', \mathbb{P})  &\le \mathbb{E}_{\mathbb{P}'}\left[\sum_{t=1}^{\tau^n(i)} \mathrm{D}(P'_{a^n_t}, P_{a^n_t}) \right]\\
    &\le \mathbb{E}_{\mathbb{P}'}\left[\sum_{t=1}^{\tau^n(i)} \mathrm{D}\sbr{\Ncal\rbr{\inner{a^n_t}{\phi^n},1}, \Ncal\rbr{\inner{a^n_t}{\phi^{n'}},1}} \right]\\
    &= \frac12 \mathbb{E}_{\mathbb{P}'}\left[\sum_{t=1}^{\tau^n(i)} \inner{a^n_t}{\phi^n-\phi^{n'}}^2 \right]\tag{\cite{lattimore2020bandit} Eq. (24.1)}\\
    &= \frac12 \mathbb{E}_{\mathbb{P}'}\left[\sum_{t=1}^{\tau^n(i)} (a^n_t(i))^2 \cdot \rbr{\phi^n(i)-\phi^{n'}(i)}^2\right] \tag{$\phi^n$ is the same as $\phi^{n'}$ except at dimension $i$}\\
    &= 2 \varepsilon^2 \mathbb{E}_{\mathbb{P}'}\left[\sum_{t=1}^{\tau^n(i)} (a^n_t(i))^2\right] 
\end{align*}

\end{proof}

\begin{lemma}[Stopping-Time Version of Divergence Decomposition for General Action Spaces]
\label{lem:div_decom_stop_gen_act}
Consider two bandit environments, $P = (P_a)_{a \in \mathcal{A}}$ and $P' = (P'_a)_{a \in \mathcal{A}}$, where $\mathcal{A}$ is a general action space. Let $\nu = \cbr{\nu_1, \cdots, \nu_T}$ be a policy, where $\nu_t$ is the policy at step $t$, and let $\mathbb{P}_\nu$ and $\mathbb{P}_\nu'$ be the corresponding probability measures on the history $H_n = (A_1, X_1, \dots, A_n, X_n)$. 
\footnote{When it is clear from the text, we will drop the subscript $\nu$ when mentioning $\PP_\nu$ and $\PP_\nu'$.}
Let $\tau$ be an $(\mathcal{F}_t)_{t=1}^T$- measurable ($(\mathcal{F}_t)$- measurable in short)
stopping time, where $\mathcal{F}_t = \sigma(A_1, X_1, \dots, A_t, X_t)$. Then, for any random element $X$ that is $\mathcal{F}_\tau$-measurable, the following inequality holds:
$$
\mathrm{D}(\mathbb{P}_{X}, \mathbb{P}'_{X}) \le \mathbb{E}_{\mathbb{P}_{\nu}}\left[ \sum_{t=1}^\tau \mathrm{D}(P_{A_t}, P'_{A_t}) \right]
$$
where $\mathrm{D}(\cdot, \cdot)$ denotes the Kullback--Leibler (KL) divergence, and $\mathbb{P}_{\nu,X}$ and $\mathbb{P}_{\nu',X}$ are the laws of $X$ under $\mathbb{P}_{\nu}$ and $\mathbb{P}_{\nu'}$, respectively.
\end{lemma}

\begin{proof}

The following proof is inspired by \cite{lattimore2020bandit}'s Exercise 15.7 and 15.8.

Let $L_\tau$ be the likelihood ratio of $\mathbb{P}_{\nu}$ with respect to $\mathbb{P}_{\nu'}$ restricted to the stopped $\sigma$-algebra $\mathcal{F}_\tau$. Assuming the measures are mutually absolutely continuous, the likelihood ratio is:
$$
L_\tau = \frac{d\mathbb{P}_{\nu, \mathcal{F}_\tau}}{d\mathbb{P}_{\nu', \mathcal{F}_\tau}} = \prod_{t=1}^\tau \frac{dP_{A_t}(X_t)}{dP'_{A_t}(X_t)}
\frac{d \nu (A_t | H_{t-1})}{d \nu (A_t | H_{t-1})} = \prod_{t=1}^\tau \frac{dP_{A_t}(X_t)}{dP'_{A_t}(X_t)}
$$
where in the second equality, we use the fact that when the bandit algorithm $\nu$ is fixed, its action selection rule at every time step (represented
using $d \nu(A_t \mid H_{t-1})$) are identical when interacting with environments $\PP$ and $\PP'$.

Then, we have:
\begin{align*}
    \mathrm{D}(\mathbb{P}_{\nu, \mathcal{F}_\tau}, \mathbb{P}_{\nu', \mathcal{F}_\tau}) &= \mathbb{E}_{\mathbb{P}_{\nu}}\left[\log L_\tau\right]\tag{By definition}\\
    &= \mathbb{E}_{\mathbb{P}_{\nu}}\left[ \sum_{t=1}^\tau \log \frac{dP_{A_t}(X_t)}{dP'_{A_t}(X_t)} \right]\\
    &= \sum_{t=1}^T \mathbb{E}_{\mathbb{P}_{\nu}}\left[ \mathbb{I}\{t \le \tau\} \log \frac{dP_{A_t}(X_t)}{dP'_{A_t}(X_t)} \right]\tag{Move the sum out when $\tau$ is a r.v.}\\
    &= \sum_{t=1}^T \mathbb{E}_{\mathbb{P}_{\nu}}\left[  \mathbb{E}_{\mathbb{P}_{\nu}}\left[\mathbb{I}\{t \le \tau\} \cdot \log \frac{dP_{A_t}(X_t)}{dP'_{A_t}(X_t)} \bigg| \mathcal{F}_{t-1} \right] \right]\tag{Tower property}\\
    &= \sum_{t=1}^T \mathbb{E}_{\mathbb{P}_{\nu}}\left[ \mathbb{I}\{t \le \tau\} \cdot \mathbb{E}_{\mathbb{P}_{\nu}}\left[ \log \frac{dP_{A_t}(X_t)}{dP'_{A_t}(X_t)} \bigg| \mathcal{F}_{t-1} \right] \right] \tag{$\tau$ is an $(\Fcal_t)$-stopping time, then $\mathbb{I}\{\tau > t-1\}$ is $\Fcal_{t-1}$ measurable}\\
    &= \sum_{t=1}^T \mathbb{E}_{\mathbb{P}_{\nu}}\left[ \mathbb{I}\{t \le \tau\} \cdot\mathbb{E}_{\mathbb{P}_{\nu}}\left[ \mathrm{D}(P_{A_t}, P'_{A_t}) \bigg| \mathcal{F}_{t-1} \right] \right] \tag{By definition}\\
    &= \mathbb{E}_{\mathbb{P}_{\nu}}\left[ \sum_{t=1}^\tau \mathrm{D}(P_{A_t}, P'_{A_t}) \right] \tag{Tower property}\\
\end{align*}

Since $X$ is $\mathcal{F}_\tau$-measurable, it is a post-processing of the history up to time $\tau$. By the Data Processing Inequality for KL divergence, we have:
    $$
    \mathrm{D}(\mathbb{P}_{\nu,X}, \mathbb{P}_{\nu',X}) \le \mathrm{D}(\mathbb{P}_{\nu, \mathcal{F}_\tau}, \mathbb{P}_{\nu', \mathcal{F}_\tau})
    $$

Combining with the result above, the proof is completed.

\end{proof}

\end{document}